%% file: 0-main.tex
\PassOptionsToPackage{dvipsnames,table}{xcolor} \documentclass{article} \usepackage{iclr2027_conference,times}

\input{math_commands.tex}

\usepackage{hyperref}
\usepackage{url}

\input{0-preamble}
\input{0-defs}

    \hypersetup{urlcolor=black,citecolor=black,linkcolor=black}

\title{Knowing Where to Go: Generalizing Mobile Manipulation to Unseen Environments from a Single Video}

\author{\makebox[\dimexpr\textwidth-2\tabcolsep\relax][c]{\normalfont
\begin{tabular}{@{}c@{}}
Albert Wilcox\textsuperscript{1,2,3}, Carl Brander\textsuperscript{3}, Isar Meijer\textsuperscript{3},
Animesh Garg\textsuperscript{1}, Marc Pollefeys\textsuperscript{2,3}, Oier Mees\textsuperscript{2,3} \\
\textsuperscript{1}Georgia Institute of Technology \quad
\textsuperscript{2}ETH Zurich \quad
\textsuperscript{3}Microsoft
\end{tabular}}}

\hypersetup{
    pdfauthor={Albert Wilcox, Carl Brander, Isar Meijer, Animesh Garg, Marc Pollefeys, Oier Mees},
    pdftitle={Knowing Where to Go: Generalizing Mobile Manipulation to Unseen Environments from a Single Video}
}

\iclrfinalcopy
\begin{document}
\etocdepthtag{main}

\maketitle

    \lhead{Preprint}

\input{figures/teaser_story}

\begin{abstract}
A key limitation of current vision-language-action models (VLAs) for mobile manipulation is that even policies that reliably perform a task in familiar environments often fail to generalize to unseen multi-room layouts. We find that providing these policies with oracle spatial guidance largely prevents this degradation. Motivated by this observation, we propose a hierarchical approach in which a high-level policy infers spatial guidance from a single video tour of an unfamiliar environment, enabling a frozen VLA to reuse its navigation and manipulation skills in new layouts. Specifically, we systematically study how to represent the video tour to enable a vision-language model to predict subtasks and the relative locations of navigation targets. We find that the spatial representations that yield the most accurate in-distribution predictions transfer poorly to new environments, whereas explicitly predicting the 3D structure of the environment from the video tour yields the strongest generalization. Across ten simulated mobile manipulation tasks, our approach more than doubles the performance of two state-of-the-art VLAs, $\pi_{0.5}$ and XR-1, in our most challenging unseen layouts.
With XR-1 as the low-level policy, our approach increases the task success rate from 4.0\% to 18.5\% and the fraction of completed object placements from 19.5\% to 49.6\%, matching oracle spatial guidance and more than doubling that of a zero-shot GPT-6 Astra planner. Videos are available at \url{https://pairlab.github.io/know-where-to-go}.

\end{abstract}

\input{1-intro}
\input{2-related-work}
\input{3-mobile-manip-limitations}
\input{4-method}
\input{5-spatial-representations}
\input{6-spatial-mobile-manipulation}
\input{7-discussion-conclusion}

\clearpage

\input{references.bbl}
\newpage
\input{8-appendix}

\end{document}

%% file: math_commands.tex
\usepackage{amsmath,amsfonts,bm}

\def\eqref#1{equation~\ref{#1}}

\def\1{\bm{1}}

\DeclareMathAlphabet{\mathsfit}{\encodingdefault}{\sfdefault}{m}{sl}
\SetMathAlphabet{\mathsfit}{bold}{\encodingdefault}{\sfdefault}{bx}{n}

%% file: 0-preamble.tex
\usepackage{etoolbox} \usepackage[utf8]{inputenc} \usepackage[T1]{fontenc}    \usepackage{fonttable}
\usepackage[english]{babel} \usepackage[protrusion=true,expansion=true]{microtype}

\usepackage{cancel}
\usepackage{csquotes}
\usepackage{listings}
\usepackage{nameref}
\usepackage{paralist}
\usepackage{xspace}
\usepackage{setspace}
\usepackage{makeidx}
\usepackage{pdfpages}
\usepackage{etoc} \usepackage[dvipsnames,table]{xcolor}

\usepackage{amsmath,amssymb} \usepackage{amsfonts}       \usepackage{mathrsfs} \usepackage{mathtools}
\usepackage{array} \usepackage{nicefrac}       \usepackage{breqn}          \usepackage{textcomp}
\usepackage{bm} \usepackage{pifont}
\usepackage[
  separate-uncertainty = true,
  multi-part-units = repeat
]{siunitx}
\usepackage{afterpage}
\usepackage{wasysym}

\usepackage{graphicx}
\usepackage{wrapfig}
\usepackage{adjustbox} \usepackage{epsfig}

\usepackage{float}
\usepackage{stfloats}

\usepackage{placeins}
\usepackage{subcaption}
\usepackage[font=small,labelfont=bf]{caption}
\usepackage{lscape}

\usepackage{tikz}  \usepackage{makecell}
\usepackage{overpic}
\usepackage{algorithm}
\usepackage[noend]{algpseudocode}

\usepackage{array} \usepackage{tabularx}
\usepackage{multirow}
\usepackage{multicol}
\usepackage{booktabs}   \usepackage{tablefootnote}
\usepackage{longtable}

\usepackage{paralist}
\usepackage{enumitem}
\setlist[itemize]{noitemsep,leftmargin=*,topsep=0in}
\setlist[enumerate]{noitemsep,leftmargin=*,topsep=0in}

\usepackage{url}            \PassOptionsToPackage{table}{xcolor}
\usepackage{color,colortbl} \usepackage{soul}

\PassOptionsToPackage{capitalize, noabbrev}{cleveref}

\hypersetup{pagebackref=false,breaklinks=true,colorlinks,urlcolor=blue!45!black,citecolor=blue!45!black,linkcolor=blue!45!black,bookmarks=false}

\newcommand{\Table}[1]{Table~\ref{tab:#1}}

\usepackage{bbm}

\usepackage[rightcaption]{sidecap} \sidecaptionvpos{table}{c}

%% file: 0-defs.tex


\newcommand{\appref}[1]{App.~\ref{#1}}

%% file: figures/teaser_story.tex
\begin{center}
    \captionsetup{type=figure}
    \includegraphics[width=\linewidth]{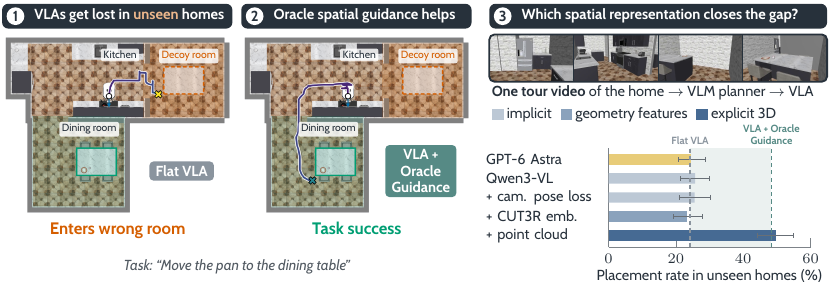}
    \caption{
         \textbf{Knowing where to go.}
        \textbf{(1)} State-of-the-art vision-language-action models (VLAs) often fail to generalize to unfamiliar multi-room layouts. Here, XR-1 \citep{team2026xiaomi} enters the wrong room.
        \textbf{(2)} Simply providing oracle spatial guidance enables the robot to complete the task.
        \textbf{(3)} Can a single video tour of an unseen home provide equally effective spatial guidance?
        Our approach leverages the 3D structure inferred from the tour to guide a frozen VLA, achieving a placement rate more than twice that of a zero-shot GPT-6 Astra planner and matching that of oracle spatial guidance.
    }
    \label{fig:teaser}
\end{center}

%% file: 1-intro.tex
\section{Introduction}
\label{sec:intro}
Vision-language-action models (VLAs) have emerged as a promising approach for generalist robot control, combining large-scale vision-language pretraining with robot action data to acquire broad manipulation skills and generalize to new tasks, objects and environments \citep{intelligence2025pi05,generalist2026gen15,geminiroboticsteam2025geminirobotics15pushing,kim2024openvla}.
Recent models have extended these capabilities beyond tabletop manipulation to mobile settings, where a single policy can jointly navigate and manipulate \citep{intelligence2025pi05,team2026xiaomi,intelligence2026pi07steerablegeneralistrobotic,nvidia2025gr00tn1openfoundation}.
However, generalizing mobile manipulation skills to unfamiliar environments poses an additional challenge.
While experience across many homes can teach a robot how to pick up a pan, carry it through a doorway, and place it on a dining table, knowing which doorway leads to the dining room requires knowledge specific to the home in which it operates.

Ideally, deploying a generalist mobile manipulation policy in a new home would be as simple as showing the robot around once. A user could record a short video tour of their home with a smartphone and provide it as context to the policy. Such a video could be collected independently of any particular task and reused across many subsequent tasks, without requiring additional robot demonstrations or finetuning the policy.
This raises a natural question: \emph{how can a robot leverage this spatial context to transfer its navigation and manipulation skills to an unfamiliar environment?}

In this work, we first investigate to what extent the spatial understanding of current mobile manipulation policies limits their ability to generalize to unseen multi-room layouts.
We find that even state-of-the-art policies frequently resort to reactive exploration, repeatedly searching irrelevant parts of the environment (\autoref{sec:spatial-limitations}).
Interestingly, simply providing the ground-truth distance and direction to their navigation targets recovers much of the lost performance (\autoref{sec:motivating-exp}).
Motivated by this observation, we propose a hierarchical approach in which a vision-language model (VLM) uses the video tour and the robot's current observations to predict subtasks for a frozen egocentric VLA, augmenting navigation subtasks with the predicted distance and direction to the target (\autoref{sec:architecture}).

A key question is how to represent the video tour to enable the VLM to localize out-of-view objects as the robot moves through the environment. Recent work has sought to improve spatial reasoning in VLMs through spatial supervision \citep{yang2025cambriansspatialsupersensingvideo,yang2026cambrianpposegroundedvideounderstanding}, geometric features \citep{fan2026vlm3rvisionlanguagemodelsaugmented,qu2026loc3rvlmlanguagebasedlocalization3d,zhang2026spatialstacklayeredgeometrylanguagefusion,huang20253drsmllmsneed3daware,wang2025ross3dreconstructivevisualinstruction} and explicit 3D representations \citep{zhu2025llava3dsimpleeffectivepathway,lin2026qwen3d,liang2026hispatialtaminghierarchical3d,hong20233dllminjecting3dworld}.
However, it remains unclear which of these representations generalize best and whether improvements on spatial reasoning benchmarks \citep{yang2024think,zhang2026gstbench,jia2026omnispatialcomprehensivespatialreasoning,mayer2025ivisparinteractivevisualspatial} translate into better robot control. Our contributions are threefold:
\begin{itemize}[leftmargin=*,topsep=2pt,itemsep=1pt,parsep=0pt]
    \item \textbf{A spatially grounded hierarchical VLA.}
    We introduce a hierarchical policy that combines navigation and manipulation skills learned across many environments with spatial knowledge acquired from a single video tour at deployment time (\autoref{sec:architecture}).
    \item \textbf{A systematic study of spatial VLMs.}
    Using a common backbone and training dataset, we compare different approaches to incorporating  spatial information into VLMs.
    We find that Qwen-3D \citep{lin2026qwen3d}, which conditions on 3D feature maps, generalizes best to new environments despite substantially lower in-distribution accuracy (\autoref{sec:spatial-study}).
    \item \textbf{Generalization to unseen multi-room layouts.} We extend RoboCasa365 \citep{robocasa365} to evaluate mobile manipulation under systematic changes in spatial layout. In our hardest setting, we more than quadruple XR-1's task success ($4.0\%$ to $18.5\%$), matching the placement rate of oracle guidance and more than doubling that of zero-shot GPT-6 Astra (\autoref{sec:spatial-mobile-manipulation}).
\end{itemize}

%% file: 2-related-work.tex
\section{Related Work}
\label{sec:related}

\subsection{Mobile Manipulation}
\label{sec:rw-mobile-manip}

Existing mobile manipulation and vision-and-language navigation (VLN) pipelines \citep{anderson2018vln,krantz2020vlnce} typically rely on explicit spatial representations such as 3D metric maps \citep{huang2023vlmaps,huang25mslmaps}, hierarchical scene graphs \citep{rana2023sayplan} or topological graphs \citep{chiang2024mobilityvla} which can be brittle and limit scalability in novel environments. Recent foundation model approaches to VLN \citep{cheng2025navila,hirose24lelan} often focus strictly on navigation. In contrast,  our approach does not require an explicit map for planning. By directly processing a prior video tour, we jointly predict both navigation and manipulation actions to achieve end-to-end task completion in unseen multi-room environments.

For manipulation, recent VLAs use intermediate language commands, visual plans or explicit reasoning to guide low-level action generation
\citep{shi2025hirobotopenendedinstruction,li2025hamster,geminiroboticsteam2025geminirobotics15pushing,intelligence2025pi05,Zawalski24-ecot,chen2026steerable,sukup2026aware}.
These approaches improve manipulation performance and generalization to unseen homes, but their evaluations focus on single-room tasks. Extending to multi-room
environments requires knowing where task-relevant objects are beyond the robot's
immediate observations. Indeed, $\pi_{0.5}$ \citep{intelligence2025pi05} identifies
richer context and memory as necessary extensions for navigating between rooms
and remembering where objects are stored. We provide spatial context through a
prior video tour and compare representations for a foundation-model planner,
while a learned egocentric policy executes navigation and manipulation.

Existing benchmarks like RoboCasa, RoboCasa365 \citep{nasiriany2024robocasa,robocasa365}, and EBench \citep{gao2026ebench} focus strictly on single-room manipulation. While Habitat 2.0 \citep{szot2021habitat2} and HomeRobot OVMM \citep{yenamandra2023homerobot} test multi-room settings, they predate modern VLAs and rely on exact object coordinates or active online search rather than prior spatial context. Additionally, the 2025 BEHAVIOR Challenge \citep{li2024behavior1khumancenteredembodiedai} features long-horizon multi-room tasks but evaluates policies exclusively within seen training environments. To our knowledge, no simulated benchmark evaluates VLA mobile manipulation in unseen multi-room settings. We extend RoboCasa365 with unseen layouts (\autoref{sec:eval-protocol}) to probe this frontier.

\subsection{Spatial Understanding in Vision-Language Models}
\label{sec:rw-spatial-understanding}

Progress in VLM spatial understanding is difficult to assess because benchmarks
mix distinct capabilities and can reward shortcuts. VSI-Bench
\citep{yang2024think} evaluates spatial understanding from indoor videos through
tasks including object counting, room-size estimation, and relative-direction
reasoning. However, \citet{brown2025benchmarkdesigners} identify exploitable
non-visual statistical shortcuts in VSI-Bench and other benchmarks, showing that
benchmark gains need not reflect improved visual understanding. GST-Bench
\citep{zhang2026gstbench} highlights that many evaluations do not cleanly separate
single-frame-solvable questions from those requiring globally consistent
cross-view reasoning. These findings make it unclear whether benchmark gains
reflect the spatial capabilities needed for robot planning. We study whether
stronger spatial reasoning translates into better mobile manipulation.

Methods for improving VLM spatial understanding fall into three
categories. \emph{Implicit spatial learning} develops spatial representations
within image- or video-based models: Cambrian-S
\citep{yang2025cambriansspatialsupersensingvideo} scales spatial question-answering, while Cambrian-P \citep{yang2026cambrianpposegroundedvideounderstanding}
adds auxiliary camera-pose prediction.
\emph{Geometric foundation-model augmentation} leverages geometric features
or supervision from pretrained 3D models. VLM-3R
\citep{fan2026vlm3rvisionlanguagemodelsaugmented} injects scene and camera-motion tokens, 3DRS
\citep{huang20253drsmllmsneed3daware} distills 3D-aware features into VLMs, and Loc3R-VLM
\citep{qu2026loc3rvlmlanguagebasedlocalization3d} uses camera-pose priors to
support layout reconstruction and viewpoint-aware reasoning.
\emph{Explicit 3D inputs} directly expose spatial structure to the VLM:
3D-LLM \citep{hong20233dllminjecting3dworld} consumes point-cloud features,
LLaVA-3D \citep{zhu2025llava3dsimpleeffectivepathway} and Qwen-3D
\citep{lin2026qwen3d} add 3D positional embeddings, and
HiSpatial \citep{liang2026hispatialtaminghierarchical3d} incorporates auxiliary metric-scale
point maps as inputs. These works continuously push the state of the art
in common spatial understanding benchmarks, but their use of different backbones
and training recipes makes it difficult to directly compare them. In this
work, we present a study across several prominent methods to find which architectural
factors are important.

%% file: 3-mobile-manip-limitations.tex
\section{Multi-Room Mobile Manipulation: Probing SoTA}
\label{sec:spatial-limitations}

We find that while state-of-the-art policies have impressive manipulation capabilities, their lack of global spatial knowledge leads them to spend their time wandering aimlessly, limiting success rates.

\subsection{Problem Setting}
\label{sec:problem-setting}

We consider multitask mobile manipulation in environments unseen during robot-policy training. We assume access to a single offline dataset $\mathcal{D}=\{(\tau_i, V_i)\}_{i=1}^N$, where $\tau_i$ is a robot demonstration and $V_i$ is an associated \textit{tour}: a prerecorded video of the environment showing its spatial layout and object locations.
Demonstrations span multiple tasks and are collected in a finite set $\mathcal{E}_{\mathrm{train}}$ of training environments.
The tours are collected at the start of each episode ($t=0$), before task execution.

At evaluation time, the policy must complete tasks in a set $\mathcal{E}_{\mathrm{test}}$ of environments disjoint from those represented in the robot-training dataset (i.e., $\mathcal{E}_{\mathrm{train}} \cap \mathcal{E}_{\mathrm{test}} = \emptyset$).
The policy receives an offline tour also at time $t=0$ and the objective is to use it to guide task execution in a new environment.

\subsection{Motivating Experiment}
\label{sec:motivating-exp}

Recent works have pushed the boundaries of mobile manipulation \citep{intelligence2025pi05,team2026xiaomi,nvidia2025gr00tn1openfoundation} and probing the capabilities of these models \citep{robocasa365}.
However, it is unclear how these models perform in unseen multi-room settings.
Thus, we present a pedagogical experiment to understand how SOTA policy performance degrades in these settings, and whether global spatial information can help recover in-distribution performance.

We experiment in our fork from RoboCasa365 described in detail in \autoref{sec:eval-protocol}, comparing results from the \texttt{Seen} and \texttt{Unseen-Hard} settings which probe in-distribution performance and performance under a large change in layout respectively.
The \texttt{Unseen-Hard} setting moves task-relevant objects to a separate room and adds a decoy room with no task-relevant objects.
We compare Xiaomi-Robotics-1 \citep{team2026xiaomi}, the current state of the art for RoboCasa365, with two variants of $\pi_{0.5}$ trained on our data mix (\autoref{sec:vla-training-details}): a flat policy conditioning on the full high-level instruction and a hierarchical policy augmented with an oracle giving it ground-truth navigation goals. {To check that the effect of the oracle is not specific to $\pi_{0.5}$, we also run the same hierarchical policy with an XR-1 executor that we trained on our data mix (XR-1 + oracle).} See \appref{sec:appendix-motivating-experiment-details} for details.

\input{figures/sota_results}

In \autoref{fig:sota-placement-rate} we study change in placement rate (\appref{sec:app-bench-metrics}) from seen to unseen settings. We find that while XR-1, which was pretrained on 100k hours of mobile manipulation data, achieves by far the best in-distribution placement rate, its performance drops $69.8\%$ under the distribution shift. $\pi_{0.5}$ sees a similar relative drop after starting from a lower in-distribution placement rate. In contrast, $\pi_{0.5} + \mathrm{oracle}$ degrades far less, dropping only $25.2\%$ and outperforming XR-1. {XR-1 + oracle follows the same pattern from a higher starting point, dropping $18.9\%$ and reaching the highest \texttt{Unseen-Hard} placement rate of all four policies ($48.4\%$).} Next, we study the total distance travelled (\autoref{fig:sota-distance}), finding that the policies travel similar distances for the seen layouts, but that XR-1 spends far more time navigating in the difficult unseen rooms. A possible explanation for this is that its extensive mobile manipulation pretraining instilled a strong prior for reactive exploration but this is insufficient for the difficult multi-room environment, leading it to wander aimlessly. We additionally study time spent in the decoy room (\autoref{fig:sota-decoy}), finding that {the two oracle policies are the only models that do} not spend substantial time in it, substantiating the claim that even SOTA reactive policies are prone to getting lost in unseen environments. We visualize representative rollouts in \appref{sec:app-sota-trajectories}.

We conclude that even state-of-the-art policies trained on extensive mobile manipulation data are poorly equipped to handle unseen multi-room environments and that ground-truth spatial information helps address this.
Consequently, we expect models with superior spatial awareness to improve mobile manipulation.

%% file: figures/sota_results.tex
\begin{figure}[t]
    \centering
    \includegraphics{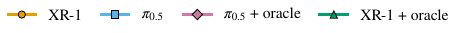}\\[1pt]
    \begin{subfigure}[b]{0.325\linewidth}
        \centering
        \includegraphics[width=\linewidth]{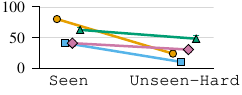}
        \caption{Placement rate (\%)}
        \label{fig:sota-placement-rate}
    \end{subfigure}\hfill
    \begin{subfigure}[b]{0.325\linewidth}
        \centering
        \includegraphics[width=\linewidth]{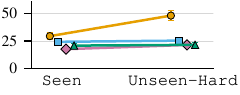}
        \caption{Distance travelled (m)}
        \label{fig:sota-distance}
    \end{subfigure}\hfill
    \begin{subfigure}[b]{0.325\linewidth}
        \centering
        \includegraphics[width=\linewidth]{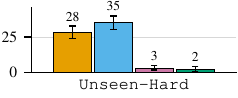}
        \caption{Time in decoy room (\%)}
        \label{fig:sota-decoy}
    \end{subfigure}
    \caption{(a) Placement rate and (b) mean distance travelled by the mobile base per episode in \texttt{Seen} and \texttt{Unseen-Hard}; (c) fraction of each \texttt{Unseen-Hard} episode spent in the decoy room.
    XR-1 achieves strong in-distribution placement rates but in unseen environments it spends more time navigating into the wrong rooms, leading to a lower placement rate.
    $\pi_{0.5}$ achieves lower in-distribution placement rate but with a navigation oracle, it spends less time travelling into the irrelevant room, leading to stronger out-of-distribution placement rates.
    {XR-1 + oracle, which pairs the same oracle with an XR-1 executor trained on our data mix, behaves the same way.}
}
    \label{fig:sota-results}
\end{figure}

%% file: 4-method.tex
\section{Building a Spatially Aware VLA}
\label{sec:architecture}

\input{figures/method_architecture}
Our findings in \autoref{sec:spatial-limitations} suggest that a generalist mobile manipulation policy could reuse its existing navigation and manipulation skills in unfamiliar environments if provided with accurate spatial guidance.
How can we infer this guidance from a single video tour of a new environment?

One possibility is to train a VLA to directly condition its actions on the video tour.
However, processing a video of an entire environment at the frequency required for low-level control can be computationally expensive.
Moreover, most existing robot datasets used to train VLAs do not include such tours.
Instead, we propose a hierarchical approach in which a high-level planner reasons about the spatial layout of the environment and communicates task-relevant spatial information to an egocentric low-level policy (Fig.~3).
This allows us to incorporate spatial context into existing VLAs without requiring them to process the tour directly.

Concretely, given a task instruction $\ell$, the robot's current visual observations $o_t$, and a representation $z_t$ of the video tour $V$, we train a high-level VLM planner $\pi_{\mathrm{high}}$ to predict the next subtask $s_t$:$    s_t \sim \pi_{\mathrm{high}}(\cdot \mid \ell, o_t, z_t).
    \label{eq:planner}
$
Motivated by our oracle experiment in \autoref{sec:motivating-exp}, we augment navigation subtasks with a \emph{navigation hint} $(d_t, \theta_t)$ specifying the predicted distance and bearing of the target relative to the robot's base.
For instance, the planner might predict \texttt{navigate to the plate (2.0 m, 0.00 rad)}.
We express both manipulation and navigation subtasks as natural language instructions, providing a common interface between the planner and the low-level policy.

The low-level VLA $\pi_{\mathrm{low}}$ predicts a chunk of $H$ actions conditioned on the resulting instruction $c_t$, its egocentric visual observations $\mathbf{o}_t$, and its proprioceptive state $q_t$:
$
    a_{t:t+H-1} \sim
    \pi_{\mathrm{low}}(\cdot \mid c_t, \mathbf{o}_t, q_t).
    \label{eq:executor}
$
Here, $c_t$ denotes the predicted subtask instruction, supplemented with the original task instruction for manipulation subtasks, and $\mathbf{o}_t$ may include a short observation history.
We instantiate the low-level policy using both $\pi_{0.5}$ \citep{intelligence2025pi05} and XR-1 \citep{team2026xiaomi}.
We keep each executor fixed across tour-conditioned planners, allowing us to study how the choice of spatial representation $z_t$ affects downstream mobile manipulation.

%% file: figures/method_architecture.tex
\begin{figure}[t]
    \centering
    \includegraphics[width=\linewidth]{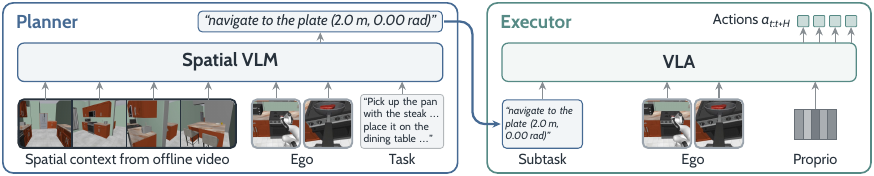}
\caption{\textbf{Our spatially grounded hierarchical VLA.} Given a task instruction, a single video tour of an unfamiliar environment, and the robot's current observations, a high-level VLM predicts subtasks augmented with the distance and direction to navigation targets. These predictions serve as language instructions to a frozen low-level VLA. This decomposition enables the robot to reuse its existing navigation and manipulation skills in new environments by inferring where to go from the video tour.}
    \label{fig:architecture}
\end{figure}

%% file: 5-spatial-representations.tex
\section{Which Spatial Representations Generalize?}
\label{sec:spatial-study}

A key question in our approach is how the high-level planner should represent the spatial information contained in the video tour.
As the robot moves through the environment, the planner must infer the relative locations of objects that may be far outside the robot's field of view, often from viewpoints that differ substantially from those observed during the tour.
To study this problem independently of low-level robot control, we train a model $f_\phi$ to predict the distance and bearing to an out-of-view object given its description $g$, the robot's current observations $o_t$ and a representation $z_t$ of the tour:
$
    (\hat{d}_t, \hat{\theta}_t) = f_\phi(g, o_t, z_t).
    \label{eq:spatial-prediction}
$

We systematically compare several approaches to incorporating geometric information into VLMs, ranging from learning spatial relationships implicitly from video to explicitly representing the 3D structure of the environment.
To facilitate comparison, we instantiate these approaches using a common VLM backbone and spatial training dataset.
We additionally evaluate publicly available spatial VLMs by finetuning them on our prediction task using LoRA.
We study how these different representations generalize within and across domains and probe what spatial information the models extract from the tour.
In \autoref{sec:spatial-mobile-manipulation}, we investigate whether these differences translate into better mobile manipulation performance.

\subsection{Incorporating Geometry into VLMs}
\label{sec:spatial-study-architectures}

To investigate how different approaches to incorporating geometry affect spatial generalization, we implement several representative methods using a common Qwen3-VL-4B backbone \citep{bai2025qwen3vltechnicalreport} and spatial training dataset.
These methods differ in whether geometric information is provided through auxiliary supervision, learned geometric features, or explicit 3D representations.
We additionally consider baselines that receive no spatial context or learn spatial relationships directly from RGB observations. Additional details are available in \autoref{sec:app-spatial-train}.

We train the following architectures:
\begin{itemize}
    \item \textit{No tour} (\textbf{NT}), which conditions only on egocentric viewpoints and serves as a baseline demonstrating performance possible without conditioning on the offline tours. This is trained for one epoch only on the polar prediction data since predicting from purely egocentric images is not supported by VSI-590K~\citep{yang2024think}.
    \item \textit{Polar head} (\textbf{PH}), which adds a polar regression head predicting target locations.
    \item \textit{Cambrian-S style} (\textbf{CS}) \citep{yang2025cambriansspatialsupersensingvideo} involving no explicit spatial inputs or supervision and claiming to implicitly develop spatial understanding through VQA.
    \item \textit{Cambrian-P style} (\textbf{CP}) \citep{yang2026cambrianpposegroundedvideounderstanding} adding a camera pose prediction head to encourage implicit geometric understanding.
    \item \textit{VLM-3R style} (\textbf{V3R}) \citep{fan2026vlm3rvisionlanguagemodelsaugmented} adding CUT3R \citep{cut3r} representations encoding scene geometry and camera pose as an explicit input.
    \item \textit{Qwen-3D style} (\textbf{Q3D}) \citep{lin2026qwen3d} unprojecting the scene into a point cloud, replacing Qwen3-VL's position encodings with 3D RoPE, and LoRA \citep{hu2021loralowrankadaptationlarge}  finetuning. {We use simulator depth and poses (\textbf{GT}) or estimates from Depth Anything 3 \citep{lin2025depthanything3} (\textbf{DA3}).}
\end{itemize}

Additionally, to ensure that we are fairly evaluating the capabilities of VLMs for which the authors conducted extensive full finetunes, we also LoRA finetune Cambrian-S and Cambrian-P on our {polar} prediction data for 1k gradient steps ($\approx$1 epoch). Since these models have already been trained for spatial prediction capabilities, the short LoRA run is simply intended to extract already-existent spatial understanding capabilities. We verify our CS and CP reimplementations in \appref{sec:app-vsibench}.

\subsection{Training and Evaluation Data}
\label{sec:spatial-study-data}

Motivated by SIMS-V \citep{brown2025simsvsimulatedinstructiontuningspatial}, we use ProcTHOR \citep{deitke2022procthor} environments to generate spatial training data. Each sample pairs a short tour of two connected rooms with query viewpoints from robot egocentric cameras, and asks for the {binned distance and bearing of an object selected as visible in the source tour but not from the query views}. We generate 9,120 tour videos across 4,205 houses, with 63,798 query poses and 750,324 {polar} questions. Details are in \appref{sec:app-spatial-data}.

To avoid overfitting to our ProcTHOR data, we add VSI-590K \citep{yang2024think} to our {tour-conditioned} training mix, sampling between the two with equal probability. Each ProcTHOR tour comes with six questions about different targets, which the model answers independently from a single pass over the shared tour and query images, increasing supervision density without repeatedly encoding the heavy video context (\appref{sec:app-multilabel}).

{We evaluate on approximately 2,500 questions per split across held-out MolmoSpaces houses and the \texttt{Unseen-Easy} and \texttt{Unseen-Hard} RoboCasa layouts (\appref{sec:app-spatial-eval}).}  Since we do not train on RoboCasa data, RoboCasa is out-of-distribution.

\subsection{Experiments}
\label{sec:spatial-study-results}

\input{tables/spatial_headline}
We now study which models best predict bearings in RoboCasa, and probe \textit{how} they make their predictions.

\leavevmode\autoref{tab:spatial-headline} reports bearing accuracy across held-out MolmoSpaces houses and target-domain RoboCasa layouts.
All models outperform the tour-free baseline, indicating that they extract meaningful signal from the tours.
We find that CP outperforms both CS and PH, indicating that dense camera pose supervision is helpful for developing spatial understanding and that other continuous objectives, such as bearing prediction, do not lead to a similar boost.
It performs similarly to V3R, indicating that both geometric supervision and geometric embedding inputs are potential avenues for improving VLMs.

\WFclear
\input{tables/spatial_lora}
\leavevmode{Interestingly, we observe a reversal in the relative performance of spatial representations when transferring to a new domain. While V3R achieves the highest bearing accuracy on held-out MolmoSpaces houses (78.9\%), outperforming Q3D with estimated geometry by 15.7 percentage points, Q3D outperforms V3R by 23.7 and 6.0 percentage points on the \textsc{Unseen-Easy} and \textsc{Unseen-Hard} RoboCasa splits, respectively.}
One possible explanation for this difference is that Q3D is finetuned using LoRA, whereas the other models are fully finetuned. To investigate this, we compare LoRA and full finetuning for both CP and Q3D in \autoref{tab:spatial-lora}. We observe a similar reversal even within the same architecture. Fully finetuning Q3D improves in-distribution accuracy by 15.1 percentage points, but reduces accuracy on the two RoboCasa splits by 17.2 and 12.4 percentage points, respectively. Conversely, applying LoRA to CP reduces performance across all three splits, suggesting that the stronger transfer of Q3D cannot be attributed to the choice of finetuning strategy alone.

{Taken together, these results highlight that strong spatial prediction on held-out environments from the training distribution can be a poor indicator of generalization to new domains. While differences in training recipes (\autoref{sec:app-spatial-train}) prevent us from fully isolating the effect of the spatial representation, our findings suggest that explicitly encoding 3D structure is a promising approach to improving spatial generalization in VLMs.}

Finally, we evaluate LoRA-finetuned versions of the author-released Cambrian-S and Cambrian-P checkpoints. Both achieve lower accuracy on MolmoSpaces than their corresponding reimplementations, which we fully finetune on our spatial training mixture.
{Out of distribution, they perform similarly with CP and V3R and worse than Q3D, indicating that their midtraining resulted in spatial understanding capabilities similar with ours, but not strong enough to match a version with explicit 3D inputs.}

\subsubsection{What Spatial Cues Do VLMs Rely On?}

While our spatial models outperform non-spatial baselines, it is not clear whether they are learning true multiview spatial understanding or exploiting shortcuts.
This concern is justified---previous investigations have found that popular spatial benchmark tasks are prone to non-visual shortcuts \citep{brown2025benchmarkdesigners} and often solvable from a single frame \citep{zhang2026gstbench}.

\input{tables/spatial_tour_probe}
\input{tables/spatial_occlusion}
In \autoref{tab:spatial-tour-probe} we probe the models after restricting the tour to the robot's current room (\textit{1 room}) and replacing the tour with that of another home (\textit{Wrong}).  Performance generally drops, indicating that the model does use {tour content}.
However, we also observe signal that it may learn some prior based on its location in the current room even if it never observes the target object.
Notice that for the in-distribution MolmoSpaces houses, evaluating with the \textit{1 room} tour is persistently better than evaluating with the mismatched tour or random chance. This is not the case for RoboCasa, where the one-room tour is often worse than the random tour.
{This suggests that the model may have learned to glean the location of the other room from the room that the robot is in, but this shortcut doesn't transfer to the OOD RoboCasa rooms.}

{Finally, we compare unperturbed (\textit{Seen}) tours with variants that mask out the target (\textit{Masked}) and make the target and dining table fully invisible (\textit{Hidden}) on matched questions (\autoref{tab:spatial-occlusion}). Target masking generally reduces accuracy in MolmoSpaces, but the effect is less pronounced in RoboCasa. Hiding the target and table reduces accuracy further. Evidently, the model uses a range of clues from the surroundings to localize the object, rather than exclusively finding the object itself.}

%% file: tables/spatial_headline.tex
\begin{table}[t]
    \centering
    \footnotesize
    \setlength{\tabcolsep}{4.5pt}
    \caption{{Egocentric bearing accuracy (\%, within one of 16 angular bins) on held-out MolmoSpaces houses and unseen RoboCasa layouts. Q3D uses simulator depth and poses for query and tour views (GT), or estimates them from RGB with known calibration (DA3). Bold marks the best result per split.}}
    \label{tab:spatial-headline}
    \begin{tabular}{lcc@{\hspace{12pt}}ccccccc}
        \toprule
        & \multicolumn{2}{c}{{\textit{Released 7B, LoRA-ft.}}} & \multicolumn{7}{c}{{\textit{Qwen3-VL-4B, midtrained}}} \\
        \cmidrule(lr){2-3} \cmidrule(lr){4-10}
        & {Cam.-S} & {Cam.-P} & {NT} & {PH} & {CS} & {CP} & {V3R} & {Q3D DA3} & {Q3D GT} \\
        \midrule
        {MolmoSpaces} & {49.5} & {61.0} & {32.7} & {77.7} & {77.7} & {78.5} & {\textbf{78.9}} & {63.2} & {67.7} \\
        {RoboCasa Easy} & {35.7} & {49.5} & {31.3} & {45.3} & {38.3} & {48.7} & {47.6} & {\textbf{71.3}} & {69.4} \\
        {RoboCasa Hard} & {30.1} & {42.5} & {23.9} & {38.5} & {35.5} & {40.3} & {47.8} & {\textbf{53.8}} & {57.4} \\
        \bottomrule
    \end{tabular}
\end{table}

%% file: tables/spatial_lora.tex
\begin{wraptable}{r}{0.44\textwidth}
    \centering
    \footnotesize
    \caption{{Effect of LoRA versus full finetuning on bearing accuracy (\%) at 10k steps. Full finetuning improves Q3D's MolmoSpaces accuracy but reduces transfer to RoboCasa; CP benefits from full finetuning on all three splits.}}
    \label{tab:spatial-lora}
    \begin{tabular}{lccc}
        \toprule
        & {Houses} & {Easy} & {Hard} \\
        \midrule
        \multicolumn{4}{l}{{\textit{CP}}} \\
        {\quad LoRA} & {51.4} & {38.1} & {33.8} \\
        {\quad Full} & {\textbf{78.5}} & {\textbf{48.7}} & {\textbf{40.3}} \\
        \multicolumn{4}{l}{{\textit{Q3D GT}}} \\
        {\quad LoRA} & {67.7} & {69.4} & {57.2} \\
        {\quad Full} & {82.8} & {52.2} & {44.8} \\
        \bottomrule
    \end{tabular}
\end{wraptable}

%% file: tables/spatial_tour_probe.tex
\begin{table}[t]
    \centering
    \footnotesize
    \setlength{\tabcolsep}{4pt}
    \caption{{Tour dependence: bearing accuracy (\%) with the full tour (\textit{Full}), the robot's current room only (\textit{1 room}), or another scene's tour (\textit{Wrong}).}}
    \label{tab:spatial-tour-probe}
    \begin{tabular}{lccccccccc}
        \toprule
        & \multicolumn{3}{c}{{MolmoSpaces}} & \multicolumn{3}{c}{{RoboCasa Easy}} & \multicolumn{3}{c}{{RoboCasa Hard}} \\
        \cmidrule(lr){2-4} \cmidrule(lr){5-7} \cmidrule(lr){8-10}
        {Model} & {Full} & {1 room} & {Wrong} & {Full} & {1 room} & {Wrong} & {Full} & {1 room} & {Wrong} \\
        \midrule
        \multicolumn{10}{l}{{\textit{Released 7B, LoRA-ft.}}} \\
        {Cam.-S} & {49.5} & {37.6} & {27.1} & {35.7} & {32.6} & {27.4} & {30.1} & {29.7} & {24.2} \\
        {Cam.-P} & {61.0} & {41.6} & {24.8} & {49.5} & {37.1} & {34.6} & {42.5} & {30.1} & {31.3} \\
        \midrule
        \multicolumn{10}{l}{{\textit{Qwen3-VL-4B, midtrained (ours)}}} \\
        {CS} & {77.7} & {39.4} & {23.8} & {38.3} & {23.2} & {25.1} & {35.5} & {24.6} & {22.8} \\
        {CP} & {78.5} & {38.1} & {23.8} & {48.7} & {25.2} & {27.3} & {40.3} & {23.7} & {22.9} \\
        {V3R} & {78.7} & {36.1} & {25.8} & {48.0} & {24.1} & {26.8} & {47.8} & {23.8} & {20.7} \\
        {Q3D DA3} & {63.0} & {28.3} & {19.6} & {71.8} & {43.1} & {34.9} & {53.9} & {26.9} & {30.2} \\
        {Q3D GT} & {67.7} & {28.4} & {17.3} & {69.4} & {29.8} & {25.1} & {57.2} & {20.9} & {21.9} \\
        \bottomrule
    \end{tabular}
\end{table}

%% file: tables/spatial_occlusion.tex
\begin{table}[t]
    \centering
    \footnotesize
    \setlength{\tabcolsep}{1.5pt}
    \caption{Bearing accuracy (\%) with the original tour (\textit{Seen}), the target covered by a black square (\textit{Masked}), or the target and its support group hidden (\textit{Hidden}).}
    \label{tab:spatial-occlusion}
    \begin{tabular*}{\textwidth}{@{\extracolsep{\fill}}l*{9}{c}@{}}
        \toprule
        & \multicolumn{3}{c}{{MolmoSpaces}} & \multicolumn{3}{c}{{RoboCasa Easy}} & \multicolumn{3}{c}{{RoboCasa Hard}} \\
        \cmidrule(lr){2-4} \cmidrule(lr){5-7} \cmidrule(lr){8-10}
        {Model} & {Seen} & {Masked} & {Hidden} & {Seen} & {Masked} & {Hidden} & {Seen} & {Masked} & {Hidden} \\
        \midrule
        \multicolumn{10}{l}{{\textit{Released 7B, LoRA-ft.}}} \\
        {Cam.-S} & {49.5} & {44.4} & {44.6} & {35.7} & {34.6} & {35.2} & {30.1} & {29.8} & {33.0} \\
        {Cam.-P} & {61.0} & {52.3} & {49.5} & {49.5} & {51.1} & {43.7} & {42.5} & {41.4} & {33.0} \\
        \midrule
        \multicolumn{10}{l}{{\textit{Qwen3-VL-4B, midtrained (ours)}}} \\
        {CS} & {77.7} & {62.3} & {53.7} & {38.3} & {33.2} & {30.6} & {35.5} & {28.5} & {27.9} \\
        {CP} & {78.5} & {61.8} & {53.9} & {48.7} & {42.3} & {34.5} & {40.3} & {33.8} & {28.9} \\
        {V3R} & {78.9} & {63.6} & {54.7} & {47.6} & {42.9} & {30.3} & {47.8} & {42.5} & {27.8} \\
        {Q3D DA3} & {63.2} & {57.8} & {53.9} & {71.3} & {71.8} & {46.1} & {53.8} & {53.7} & {34.0} \\
        {Q3D GT} & {67.7} & {63.1} & {57.6} & {69.4} & {70.8} & {41.9} & {57.4} & {59.7} & {34.1} \\
        \bottomrule
    \end{tabular*}
\end{table}

%% file: 6-spatial-mobile-manipulation.tex
\section{Does Better Spatial Understanding Improve Mobile Manipulation?}
\label{sec:spatial-mobile-manipulation}

Having studied spatial generalization independently of low-level robot control in \autoref{sec:spatial-study}, we now investigate to what extent improvements in spatial prediction translate into better mobile manipulation in unfamiliar environments.

\subsection{Evaluation Protocol}
\label{sec:eval-protocol}

As no existing simulated benchmark evaluates VLA mobile manipulation policies in unseen multi-room layouts (\autoref{sec:rw-mobile-manip}), we contribute one building on RoboCasa365 \citep{robocasa365}.

We select ten navigation-heavy RoboCasa365 tasks and execute them in unseen layouts where task-relevant objects are in a new room.
We evaluate policies in three settings (examples in \autoref{fig:app-layout-lineage}): \texttt{Seen}, the training kitchens, with all objects in the kitchen; \texttt{Unseen-Easy}, new layouts with the dining table moved to a separate room; and \texttt{Unseen-Hard}, which also adds a room holding a decoy table.
The policy receives a tour video at $t=0$ of the kitchen and dining room.
These tasks are long-horizon, requiring several successful $(\mathrm{pick}, \mathrm{navigate}, \mathrm{place})$ sequences to achieve full task success and resulting in low and noisy success rates. To address this, we report the \emph{placement rate}, the fraction of a task's placements completed, averaged over episodes.
For more details see \appref{sec:appendix-benchmark-details}.

\begin{table}[t]
    \input{tables/vla_headline}
    \vspace{0.8em}

    \begin{minipage}{\textwidth}
        \captionsetup{type=figure}
        \centering

            \includegraphics[width=\linewidth]{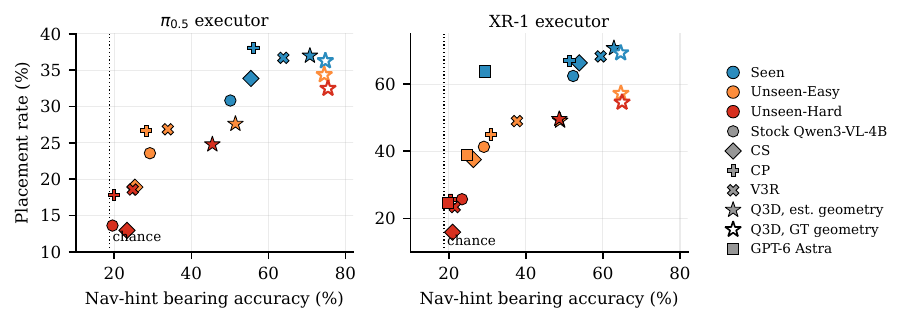}

        \caption{Navigation-hint bearing accuracy during rollouts {(within one bin, excluding queries missing angles)} against placement rate from \Table{vla-headline}, {for the $\pi_{0.5}$ (left) and XR-1 (right) executors. Placement rate closely tracks hint accuracy (Pearson $r=0.89$ and $0.85$).}}
\label{fig:vla-hint-vs-pr}
    \end{minipage}
\end{table}

\subsection{Training Details}
\label{sec:vla-training-details}

We train on the RoboCasa365 pretraining dataset \citep{robocasa365}, which includes 100 demonstrations each across 300 tasks. All policies are trained on a mixture that samples 80\% of action windows from these demonstrations and 20\% from object-directed navigation demonstrations in MolmoSpaces \citep{molmospaces2026}. We adapt subtask-conditioned executors from $\pi_{0.5}$ \citep{intelligence2025pi05} and Xiaomi Robotics 1 (XR-1) \citep{team2026xiaomi}. \appref{sec:app-vla-train} describes how the flat and hierarchical executors are derived from a shared midtraining run.

Every fine-tuned planner is a Qwen3-VL-4B model initialized from the corresponding checkpoint of \autoref{sec:spatial-study} and fine-tuned to generate the next subtask as text, on a mixture of 80\% RoboCasa demonstrations with their tours and 20\% MolmoSpaces bearing and distance questions rewritten as navigation subtasks. The target includes a binned polar hint (distance and bearing to the goal) for navigation subtasks. All planners share the same executor checkpoint {within each executor comparison}.

\subsection{Experiments}
\label{sec:vla-experiments}

We compare the following methods:
\begin{itemize}
    \item \textbf{Flat}, a baseline flat VLA.
    \item \textbf{Hier., no nav hint} receives no spatial context and predicts no navigation hint.
\item \textbf{Hier. + nav hint}, our tour-conditioned planner--executor policy (\autoref{sec:architecture}). The planner predicts each subtask, including a polar navigation hint for navigation subtasks, and all variants share the same executor. We vary only the planner:
    \begin{itemize}
        \item \textbf{Stock Qwen3-VL-4B}, fine-tuned for subtask prediction without spatial midtraining.
        \item \textbf{CS}, \textbf{CP} and \textbf{V3R}, the midtrained models of \autoref{sec:spatial-study}, which see the tour as an RGB video.
        \item \textbf{Q3D}, which lifts the tour into a 3D point cloud using its depth and camera poses. We estimate these from RGB {with DA3 and online SLAM refinement} (\emph{est.\ geometry}, \appref{sec:app-qwen3d-est-geometry}) and also report a privileged variant that receives the simulator's ground-truth values (\emph{GT geometry}).
    \end{itemize}
\end{itemize}

We additionally evaluate GPT-6 Astra \citep{openai2026gpt6astra}, a proprietary foundation-model planner, with the same XR-1 executor. It predicts subtasks and navigation hints from the tour and live RGB views without task-specific fine-tuning. \appref{sec:app-astra} describes its prompts, memory and inference protocol.

\paragraph{Better spatial planners lead to better mobile manipulation.}
\autoref{tab:vla-headline} reports placement rates.
Whereas the flat {$\pi_{0.5}$} policy maintains only $26\%$ of its \texttt{Seen} performance in \texttt{Unseen-Hard}, the spatially aware policies are much more robust, with {estimated-geometry} Q3D retaining $67\%$.
Neither a non-tour-conditioned hierarchical policy nor a tour-conditioned hierarchical policy lacking spatial midtraining leads to meaningful improvement over the flat policy.
We find that geometric supervision and inputs are helpful, with both CP and V3R outperforming CS.
Finally, Q3D {with the $\pi_{0.5}$ executor} maintains $90\%$ of its \texttt{Seen} performance on \texttt{Unseen-Hard} with ground-truth geometry, but only $67\%$ when the geometry comes from our SLAM pipeline built on a state-of-the-art geometry foundation model (\appref{sec:app-qwen3d-est-geometry}), a gap of $7.7$ points. {For XR-1, the corresponding retention rates are $79\%$ and $70\%$, with a $5.0$-point gap.}
This suggests that for explicit-3D planners, reconstructing accurate geometry from RGB tours, rather than using it, is an important bottleneck.

{An important difference between the estimated geometry Qwen3D planner and the VLM-only planners is that the Q3D planner allows us to add additional proprioceptive information such as odometry and camera-to-robot-base calibration to the SLAM pipeline whereas the VLM-only planners have no principled way to make use of this information. Consequently, one interpretation of the results is that this wins by making use of classical 3D vision techniques in a way that was incompatible with the fully end-to-end VLM methods.}

\paragraph{Better spatial planners spend less time in the decoy room.}
\label{sec:app-room-choice}
\Table{vla-room-choice} reports which room each policy enters first in \texttt{Unseen-Hard}, where the kitchen connects to both the dining room and a decoy room. For both executors, open-weight policies without explicit 3D input struggle to choose the correct room: they enter the dining room first in only 41--51\% of episodes that leave the kitchen with $\pi_{0.5}$ and 28--51\% with XR-1. Neither adding a hierarchy without spatial information nor using a 2D spatial planner resolves this failure. With estimated geometry, Q3D raises correct first-room choice to 74\% for $\pi_{0.5}$ and 89\% for XR-1. With either executor, it also more than halves the fraction of episodes that ever enter the decoy room compared with open-weight policies without explicit 3D input.

\input{tables/vla_room_choice}

\paragraph{Bearing hint accuracy correlates with placement rate.}
To understand where these differences come from, \autoref{fig:vla-hint-vs-pr} plots each planner's navigation-hint accuracy during rollouts against its placement rate.
Placement rate closely tracks hint accuracy (Pearson $r = 0.89$ over all 18 planner--setting pairs {for $\pi_{0.5}$, and $r=0.85$ over 21 pairs for XR-1}), indicating that the quality of the planner's spatial estimates drives the differences in \autoref{tab:vla-headline}.
The planners that see the tour only as RGB video lose most of their hint accuracy as the setting gets harder: {with the $\pi_{0.5}$ executor,} in \texttt{Unseen-Hard} their accuracy is $19$--$25\%$, close to the $18.8\%$ expected by chance, and their placement rates ($13$--$19\%$) are correspondingly close to that of the hierarchical policy without hints ($13.0\%$).
Inaccurate hints can also hurt: stock Qwen3-VL-4B predicts the correct bearing only half the time even in \texttt{Seen}, and places fewer objects there than the no-hint policy ($30.8\%$ vs.\ $38.9\%$).
In contrast, Q3D with ground-truth geometry keeps its hint accuracy near $75\%$ in all three settings, so its placement rate changes little between them.
With estimated geometry, Q3D remains well above chance in the unseen settings ($51\%$ and $46\%$), but its hint accuracy and placement rate both fall short of ground truth.

\paragraph{GPT-6 Astra struggles to predict navigation hints.}
{Finally, we compare our finetuned planners with GPT-6 Astra \citep{openai2026gpt6astra}. In \autoref{tab:vla-headline} we observe that its performance is similar with several of our weaker planners and it achieves a placement rate slightly below half that of the Qwen3D planner for the hardest unseen layouts. Looking at the navigation hint bearing accuracy in \autoref{fig:vla-hint-vs-pr}, we see that a likely cause of this is poor navigation hint prediction accuracy. It achieves strong results in the seen environment, where navigation is easier, but fails in the unseen environments where navigation is necessary, achieving lower bearing accuracy than all the comparisons. This is further substantiated by a qualitative study in \appref{sec:app-astra-nav-hints}, where we find that Astra's predicted navigation hints move about sporadically, leading the robot to do the same, while Qwen3D's navigation hints consistently predict a target near the goal. Evidently, while Astra is known for strong high-level planning skills, its multiroom spatial understanding skills are insufficient for predicting metric navigation targets.}

%% file: tables/vla_headline.tex
\begin{minipage}{\textwidth}
    \centering
    \footnotesize
    \setlength{\tabcolsep}{5pt}
    \caption{
        Placement rate (\%) over 200 episodes (10 tasks $\times$ 20) per setting.
        The flat policy achieves strong \texttt{Seen} performance but it degrades quickly. Policies trained with implicit and explicit geometric conditioning and supervision maintain their performance best in the unseen settings.
}
    \label{tab:vla-headline}
    \begin{tabular}{lcccccc}
        \toprule
        & \multicolumn{3}{c}{{$\pi_{0.5}$ executor}} & \multicolumn{3}{c}{{XR-1 executor}} \\
        \cmidrule(lr){2-4} \cmidrule(lr){5-7}
        Method & \texttt{Seen} & \makecell{\texttt{Unseen-}\\\texttt{Easy}} & \makecell{\texttt{Unseen-}\\\texttt{Hard}} & {\texttt{Seen}} & {\makecell{\texttt{Unseen-}\\\texttt{Easy}}} & {\makecell{\texttt{Unseen-}\\\texttt{Hard}}} \\
        \midrule
        Flat & \textbf{41.6} & 20.4 & 10.9 & {63.3} & {43.2} & {19.5} \\
        Hier., no nav hint & 38.9 & 21.3 & 13.0 & {68.9} & {44.0} & {18.4} \\
        \midrule
        \multicolumn{7}{l}{\textit{Hier.\ + nav hint from VLM planner}} \\
        Stock Qwen3-VL-4B & 30.8 & 23.6 & 13.6 & {62.5} & {41.3} & {25.7} \\
        CS & 33.9 & 18.9 & 13.0 & {66.4} & {37.5} & {15.9} \\
        CP & 38.1 & 26.7 & 17.8 & {67.0} & {45.0} & {25.6} \\
        V3R & 36.7 & 26.9 & 18.6 & {68.3} & {49.0} & {23.4} \\
        Q3D, est.\ geometry & 37.0 & \textbf{27.6} & \textbf{24.8} & {\textbf{70.8}} & {\textbf{49.1}} & {\textbf{49.6}} \\
        \midrule
        \multicolumn{7}{l}{{\textit{Proprietary models}}} \\
        {GPT-6 Astra} & -- & -- & -- & {63.9} & {39.0} & {24.6} \\
        \midrule
        \multicolumn{7}{l}{\textit{Privileged: ground-truth tour geometry}} \\
        Q3D, GT geometry & 36.3 & 34.4 & 32.5 & {69.3} & {57.3} & {54.6} \\
        \bottomrule
    \end{tabular}
\end{minipage}

%% file: tables/vla_room_choice.tex
\begin{table}[!ht]
    \centering
    \footnotesize
    \setlength{\tabcolsep}{4pt}
    \caption{Room choice in \texttt{Unseen-Hard} (\%). \emph{Left kitchen}: episodes in which the base enters another room. \emph{Correct first room}: of those, the fraction whose first room is the dining room rather than the decoy room. \emph{Entered decoy}: episodes in which the base enters the decoy room at any point. For both executors, Q3D planners make the strongest room choices among learned planners.}
    \label{tab:vla-room-choice}
    \begin{tabular}{lcccccc}
        \toprule
        & \multicolumn{3}{c}{$\pi_{0.5}$ executor} & \multicolumn{3}{c}{{XR-1 executor}} \\
        \cmidrule(lr){2-4} \cmidrule(lr){5-7}
        Method & \makecell{Left\\kitchen} & \makecell{Correct first\\room $\uparrow$} & \makecell{Entered\\decoy $\downarrow$} & {\makecell{Left\\kitchen}} & {\makecell{Correct first\\room $\uparrow$}} & {\makecell{Entered\\decoy $\downarrow$}} \\
        \midrule
        Flat & 83.0 & 41.6 & 63.0 & {95.5} & {28.8} & {84.0} \\
        Hier., no nav hint & 81.0 & 46.3 & 58.0 & {93.0} & {30.1} & {79.5} \\
        \midrule
        \multicolumn{7}{l}{\textit{Hier.\ + nav hint from VLM planner}} \\
        Stock Qwen3-VL-4B & 83.5 & 41.3 & 57.5 & {94.0} & {51.1} & {59.0} \\
        CS & 86.5 & 42.2 & 58.0 & {96.0} & {28.1} & {76.0} \\
        CP & 88.5 & 45.8 & 55.0 & {95.5} & {41.9} & {64.0} \\
        V3R & 90.0 & 51.1 & 52.5 & {97.0} & {42.3} & {65.5} \\
        Q3D, est.\ geometry & 77.5 & \textbf{73.5} & \textbf{25.5} & {91.5} & {\textbf{88.5}} & {\textbf{12.0}} \\
        \midrule
        \multicolumn{7}{l}{{\textit{Proprietary models}}} \\
        {GPT-6 Astra} & -- & -- & -- & {92.0} & {60.9} & {46.5} \\
        \midrule
        \multicolumn{7}{l}{\textit{Privileged: ground-truth geometry}} \\
        Q3D, GT geometry & 85.5 & 85.4 & 16.5 & {91.5} & {93.4} & {8.5} \\
\bottomrule
    \end{tabular}
\end{table}

%% file: 7-discussion-conclusion.tex
\section{Discussion and Conclusion}
\label{sec:conclusion}

In this work, we introduce a hierarchical approach that enables generalist mobile manipulation policies to reuse their navigation and manipulation skills in unfamiliar environments given a single video tour.
By leveraging the 3D structure of the environment inferred from the tour to guide a frozen low-level policy, our approach more than doubles the placement rate of two state-of-the-art VLAs in our most challenging unseen layouts.
Interestingly, the spatial guidance inferred by our learned planner can be as effective as providing the robot with ground-truth spatial information.
These results suggest that current VLAs may already possess substantially more transferable navigation and manipulation skills than their performance in unfamiliar environments would indicate.

A key finding of our work is that the choice of spatial representation has a substantial impact on generalization.
In particular, we find that representations that yield the most accurate spatial predictions on held-out environments from the training distribution can generalize poorly to new domains.
Explicitly representing the 3D structure of the environment leads to the strongest generalization among the approaches we study, despite substantially lower in-distribution accuracy.
Importantly, these differences in spatial generalization translate into substantial differences in downstream robot performance.
Our findings suggest that evaluating spatial VLMs on their ability to generalize across environments and guide robot behavior can lead to substantially different conclusions about which representations are most effective.

More broadly, our results suggest a promising approach to scaling generalist robot policies to new environments.
While acquiring a broad repertoire of navigation and manipulation skills may require large amounts of robot experience across many environments, acquiring the spatial knowledge needed to apply these skills in a particular home may require as little as a single video of that home.
This is particularly appealing since such a video can be collected without access to a robot and independently of any particular task.
We believe that enabling generalist robot policies to acquire environment-specific knowledge through such readily available sources of data will be an important step toward deploying robots in a wide range of everyday environments.

\subsection{\texorpdfstring{{Limitations and Future Work}}{Limitations and Future Work}}
\label{sec:limitations}

While our results are encouraging, our approach has several limitations.
First, our experiments are conducted in simulation, where we systematically vary spatial layouts while keeping other factors, such as object identities and kitchen styles, within the training distribution.
An important direction for future work is to investigate how well our approach generalizes to real homes using video tours recorded by users.
Our approach also assumes known camera calibration and access to robot odometry, and its robustness to errors in either remains to be studied.
Second, while our experiments suggest that explicitly representing 3D structure is beneficial for spatial generalization, differences in the training procedures of the models we study prevent us from fully isolating its contribution.

Finally, while we assume access to a single video tour prior to task execution, a robot operating in a home over extended periods of time could continually update its spatial knowledge through its own observations and actions.
For instance, a robot that puts away a pan should subsequently know where to find it, even if its location has changed since the initial tour.
An exciting direction for future work is to investigate how generalist robot policies can accumulate and reuse such knowledge across tasks, becoming increasingly capable in a particular environment through their own experience.

\subsubsection*{Acknowledgments}
The research leading to these results has received funding from the Horizon Europe programme under grant agreement No. 101298421 (GRAIL project).

%% file: 8-appendix.tex
\clearpage
\appendix
\etocdepthtag{appendix}
\etocsettagdepth{main}{none}
\etocsettagdepth{appendix}{subsection}
\etocsettocstyle{\section*{Appendix Contents}}{}
\tableofcontents
\clearpage
\raggedbottom
\setlength{\parskip}{4pt}
\setlength{\intextsep}{\textfloatsep}
\AddToHook{cmd/section/before}{\clearpage}
\AddToHook{cmd/subsection/before}{\FloatBarrier}
\input{8.1-architecture-implementation-details}
\input{8.2-training-details}
\input{8.3-benchmark-details}
\input{8.4-experiment-details}
\input{8.5-additional-results}

%% file: 8.1-architecture-implementation-details.tex
\section{Architecture and Implementation Details}
\label{sec:appendix-architecture-implementation-details}

{We implement the CS, CP, V3R and Q3D mechanisms on Qwen3-VL-4B-Instruct and train them on distance-and-bearing prediction. All keep Qwen3-VL's vision encoder, merger and DeepStack. CS, CP and V3R use native video packing: each of the 16 tour views is repeated once so that two-frame temporal patches give one group per view. Upstream Q3D instead independently encodes 16 posed tour images and two posed query images before scene pooling; it does not use that duplicated video stream. The six questions of a training example share one encoded visual prefix, and each answer attends only to the prefix and itself. The decoder is causal except in Q3D. We score decoded answer text; the polar and pose heads are used only in training.}

\textbf{Polar head.} A two-layer MLP reads the last prompt token's hidden states from layers 12, 24 and 36 and regresses radius (smooth L1) and bearing direction (cosine loss), with weight 0.1.

\textbf{CS.} The model is trained with next-token prediction only, with no geometric inputs or auxiliary losses \citep{yang2025cambriansspatialsupersensingvideo}.

\textbf{CP.} Following Cambrian-P \citep{yang2026cambrianpposegroundedvideounderstanding}, we insert one learned camera token after each view. A randomly initialized VGGT-style head \citep{wang2025vggt} reads the final-layer hidden states at these tokens and predicts each view's translation, quaternion and field of view. Pose targets are the 16 tour views and both query views, relative to one of the query cameras, and come from MolmoSpaces only. The camera loss is L1 with weight 0.2. The VSI-Bench CP model (\appref{sec:app-vsibench}) also attends bidirectionally among visual tokens.

\textbf{V3R.} Following VLM-3R \citep{fan2026vlm3rvisionlanguagemodelsaugmented}, a frozen CUT3R \citep{cut3r} processes each view at $432\times432$ and supplies camera and patch tokens. After Qwen3-VL's merger, a new cross-attention module (8 heads, width 512) lets each view's visual tokens attend to that view's CUT3R tokens and adds the result with a 0.1-scaled residual. The language model is fully finetuned.

{\textbf{Q3D.} Following Qwen3D \citep{lin2026qwen3d}, visual tokens are unprojected with depth into the robot-base frame, mean-pooled into 5\,cm voxels and encoded with metric 3D RoPE. The 4,096-point subsampling limit applies only during training. GT uses simulator depth and camera poses for both query and tour views; DA3 estimates these from RGB (\appref{sec:app-spatial-eval}). We add a learned robot token at the origin. Scene tokens attend bidirectionally to each other but not to the question, so the six questions share one scene encoding. The LoRA adapters (rank 8) cover the attention, MLP and output layers. Downstream planners retain native-2D query images.}

\textbf{Released Cambrian-S/P.} We keep the released 7B models' native preprocessing and resolution and freeze everything except rank-16 decoder LoRA, including Cambrian-P's camera head, which receives no pose loss. Each example uses 16 images: the two query views and 14 tour frames.

%% file: 8.2-training-details.tex
\section{Training Details}
\label{sec:appendix-training-details}

\subsection{\texorpdfstring{Spatial Training Data}{Spatial Training Data}}
\label{sec:app-spatial-data}

{This appendix describes the MolmoSpaces data used to train polar position prediction in \autoref{sec:spatial-study}. Each sample pairs a short exploration video (a \emph{tour}) of two connected rooms with the robot's current camera views (the \emph{query}), and asks for distance and bearing to an object selected as visible in the source tour and not visible from the query. Labels are computed from simulator ground truth.}

{\textbf{Relation to GST-Bench.} Our pipeline closely follows the automatic generation pipeline of GST-Bench \citep{zhang2026gstbench}: it pairs an exploration video with query views sampled away from the tour path and derives labels from simulator geometry. We generate data in MolmoSpaces instead of OmniGibson with BEHAVIOR-1K, tour two connected rooms, and render the query from the robot's shoulder cameras. Training uses both semantic category references and visual references to objects marked with red boxes; the controlled evaluation uses semantic references. No top-down map is supplied as input.}

\textbf{Scenes and tours.} We use procedurally generated ProcTHOR houses \citep{deitke2022procthor} in MolmoSpaces \citep{molmospaces2026}. For each house we select pairs of adjacent rooms connected by a doorway and render one tour per pair. A tour is a camera path that starts deep in one room, passes through the doorway and ends in the other. Its viewpoints are chosen greedily so that together they see most of the objects and walls in both rooms, and each tour has at most 48 frames.

{\textbf{Queries and targets.} For each tour we place the Mobile Franka robot at several random collision-free poses inside the two toured rooms and render its two shoulder cameras. Up to six targets are selected as observed in the source tour and not observed from the query views. Targets may be in the robot's room or in the adjacent room. Visibility selection precedes temporal subsampling. RoboCasa tests query visibility using target-point projection and depth.}

{\textbf{Labels.} Bearing is measured in the horizontal plane relative to the robot base's forward axis, with $0^\circ$ ahead and positive angles left, and quantized to the nearest of 16 directions spaced $22.5^\circ$ apart. Planar distance $r$ is quantized as $I=\lfloor r/0.5+0.5\rfloor$, with no upper limit. The answer is \texttt{dI,aJ}. Exact bearing and bearing within one circular bin are distinct metrics; the latter accepts three labels and has a uniform-random baseline of $3/16$, not a strict continuous angular-error threshold.}

\textbf{Training inputs.} The model receives 16 tour frames and both query images at $256\times256$. We hold out 2\% of tours, with all their queries, for validation.

\subsection{\texorpdfstring{Training Mixture}{Training Mixture}}
\label{sec:app-spatial-mix}
{All tour-conditioned Qwen3-VL-4B recipes in \autoref{sec:spatial-study} use the same MolmoSpaces/VSI-590K sampling mixture \citep{yang2025cambriansspatialsupersensingvideo}. The no-tour baseline uses MolmoSpaces only, as do the LoRA-finetuned released Cambrian-S and Cambrian-P models.}

\textbf{Sampling.} Each training example is drawn from MolmoSpaces or VSI-590K with equal probability. A MolmoSpaces example is one tour and query with six questions about different targets. The six questions share the visual input but are answered independently, so no answer can see another. The MolmoSpaces data has 9,120 tours in 4,205 houses from ProcTHOR's training split, with 63,798 query poses and 750,324 questions; after holding out 2\% of tours and dropping queries with fewer than six targets, 119,028 examples (714,168 answers) remain for training. A VSI-590K example is a single question; after holding out 2\%, 576,857 remain.

\textbf{Questions and answers.} MolmoSpaces questions ask for both the distance and the bearing of the target, and refer to it either by its category or by a red box drawn around it in the tour. The answer is the text \texttt{dI,aJ}, where $I = \lfloor r / 0.5 + 0.5 \rfloor$ for distance $r$ in metres, with no upper limit, and $J$ is the nearest of the 16 bearing bins. VSI-590K questions and answers are used unchanged.

\textbf{Visual inputs.} For MolmoSpaces we sample 16 distinct tour frames with a random start and stride and add the robot's two shoulder images. For VSI-590K we sample 16 frames uniformly from each clip; single images and short clips are kept. All images are resized to $256 \times 256$, and no top-down maps are used.

\textbf{Pose supervision.} For recipes with a camera-pose head, MolmoSpaces supplies the poses of the 16 tour frames and the two query views, expressed relative to one of the query cameras, which alternates between the left and right shoulder. The pose loss has weight 0.2. Examples whose camera metadata is incomplete are used for question answering only. VSI-590K provides no pose targets.

\textbf{Loss balance.} The language loss is the mean over answer tokens in each batch. Because a MolmoSpaces example contributes six answers and a VSI-590K example one, MolmoSpaces supplies about six of every seven answers and, since its answers are also longer, about 93\% of supervised answer tokens. Equal sampling is therefore not equal loss weighting.

\textbf{VSI-590K sources.} \autoref{tab:app-vsi-sources} lists the question counts per source before the 2\% hold-out.

\begin{table}[H]
    \centering
    \footnotesize
    \caption{VSI-590K questions per source, before holding out 2\% for validation.}
    \label{tab:app-vsi-sources}
    \begin{tabular}{lr}
        \toprule
        Source & Questions \\
        \midrule
        Hypersim & 176,774 \\
        ScanNet++ v2 & 138,701 \\
        ScanNet & 92,145 \\
        ADT & 60,207 \\
        ARKitScenes & 57,760 \\
        YouTube room tours & 20,100 \\
        ProcTHOR & 20,092 \\
        Robotics & 19,645 \\
        S3DIS & 5,187 \\
        \midrule
        Total & 590,611 \\
        \bottomrule
    \end{tabular}
\end{table}

\subsection{\texorpdfstring{Training Settings}{Training Settings}}
\label{sec:app-spatial-train}

{All Qwen3-VL-4B recipes start from Qwen3-VL-4B-Instruct and use AdamW with a global batch of 128; tour-conditioned recipes use the mixture above, while the no-tour baseline uses MolmoSpaces only. \autoref{tab:app-spatial-train} lists recipe differences. Unless noted, the learning rate warms up over 100 steps and follows a cosine schedule over 50k steps; we report the 10k-step checkpoint, at which the learning rate is still about 90\% of its peak. The language loss is next-token prediction on the answer text.}

\begin{table}[H]
    \centering
    \footnotesize
    \caption{Training settings per recipe. LR: peak learning rates for the language model / vision encoder / new modules. WD: weight decay.}
    \label{tab:app-spatial-train}
    \begin{tabular}{llllc}
        \toprule
        Recipe & Trained & LR & Extra losses & WD \\
        \midrule
        No tour & Full & $5\mathrm{e}{-6}$ / $1\mathrm{e}{-6}$ / -- & -- & 0 \\
        Polar head & Full & $5\mathrm{e}{-6}$ / $1\mathrm{e}{-6}$ / $1\mathrm{e}{-4}$ & Polar regression (0.1) & 0 \\
        CS & Full & $5\mathrm{e}{-6}$ / $1\mathrm{e}{-6}$ / -- & -- & 0 \\
        CP & Full & $5\mathrm{e}{-6}$ / $1\mathrm{e}{-6}$ / $1\mathrm{e}{-4}$ & Camera pose (0.2) & 0 \\
        CP, LoRA & LoRA (rank 16) & $5\mathrm{e}{-6}$ / frozen / $1\mathrm{e}{-4}$ & Camera pose (0.2) & 0 \\
        V3R & Full & $5\mathrm{e}{-6}$ / $1\mathrm{e}{-6}$ / $1\mathrm{e}{-4}$ & -- & 0 \\
        Q3D (LoRA) & LoRA (rank 8) & $1\mathrm{e}{-4}$ / frozen / $1\mathrm{e}{-4}$ & -- & 0.05 \\
        Q3D, full & Full & $5\mathrm{e}{-6}$ / $1\mathrm{e}{-6}$ / $1\mathrm{e}{-4}$ & -- & 0.05 \\
        \bottomrule
    \end{tabular}
\end{table}

\textbf{Recipe details.}

In the CP recipe, only the attention layers and the pose head train for the first 1k steps, after which the rest of the language model and the vision encoder join. Its pose head predicts, for each of the 16 tour frames and two query views, the camera translation, rotation (as a quaternion) and field of view relative to one of the query cameras, with an L1 loss.

The polar head reads decoder features at one third, two thirds and the full depth and regresses the target's distance and bearing; the text answer is still trained alongside it.

The V3R recipe keeps CUT3R \citep{cut3r} frozen and trains a cross-attention module that adds its features to Qwen3-VL's visual tokens.

Q3D maps each visual token to a metric 3D point using depth and camera poses, pools visual tokens into 5\,cm voxels, and replaces the position encoding with 3D RoPE; a learned token marks the robot's position. Its LoRA variant trains rank-8 adapters and the robot token with a 2k-step warmup and a constant learning rate. Its full-finetune variant trains only the attention layers and the robot token for the first 5k steps, then the rest of the model, again at a constant learning rate after warmup.

The CP LoRA variant trains rank-16 adapters on the attention and MLP layers and the full pose head.

\textbf{No tour.} The no-tour baseline sees only the two query images, trains on MolmoSpaces alone and uses a 10k-step cosine schedule. Its held-out loss was lowest at 1k steps and rose afterwards, so we report the 1k-step checkpoint.

\textbf{Original Cambrian models.} We LoRA-finetune the released Cambrian-S and Cambrian-P 7B models on MolmoSpaces alone for 1k steps, training rank-16 adapters in the language model at a learning rate of $2\times10^{-4}$ with everything else frozen. Each example uses 16 images in total, the query views followed by tour frames, at each model's native resolution.

\subsection{Evaluation Data}
\label{sec:app-spatial-eval}

The headline, tour-dependence, target-masking, LoRA/full-finetuning and one-label evaluations use uniform sampling of available tours and count invalid answers as incorrect. In the headline, LoRA/full-finetuning and one-label tables, bold denotes the highest accuracy for each dataset and condition, including ties, excluding models supplied with ground-truth geometry. Tour-dependence and target-masking conditions within each dataset use the same questions.

{\textbf{Model-facing prompt.}}
\begin{quote}
{Relative to the robot's forward axis at its current pose, what is the position of \texttt{\{category\}} in polar coordinates (distance in metres and bearing in degrees)? Answer with the distance and bearing *bin labels* as 'dI,aJ', where dI indexes the distance bin and aJ indexes the bearing bin, e.g. d3,a5.}
\end{quote}

{\textbf{Cohorts.} MolmoSpaces has 2,597 questions in 51 held-out houses selected for cross-room targets, feasible third-room routes and observed distractors. RoboCasa has 2,561 Easy and 2,516 Hard questions from 312 and 310 scenes across all ten layouts per family.} Baseline, target-masking and invisible-target/support evaluations use identical questions.

{\textbf{Inputs.} RoboCasa tours have 96 frames at 8\,fps; MolmoSpaces tours generally have about 48 frames at 6\,fps. We sample 16 views over the full tour. CS/CP/V3R retain native temporal duplication; Q3D independently encodes 16 posed tour and two query images. Released 7B Cambrian models instead use 14 tour images and two queries at native resolution.}

{\textbf{Tour perturbations.} Target masking covers the queried target with a black square in RGB and mean-fills its depth, retaining location/range cues. For invisible target/support geometry, in RoboCasa we make the dining table, its tabletop contents and dining seating transparent.
In MolmoSpaces we hide the target, its supporting furniture and co-supported contents. We rerender RGB and depth at the original camera poses to reveal the background. Queries, labels and simulator states are unchanged in both perturbations.}

{\textbf{Estimated geometry.} Upstream DA3 jointly estimates query and tour geometry at native metric scale, without ground-truth scale fitting, tour alignment, online SLAM or depth fallback. Intrinsics and query-camera-to-robot calibration remain known; MolmoSpaces uses simulator-derived per-query mount calibration. The downstream online system is described separately in \appref{sec:app-qwen3d-est-geometry}.}

{\textbf{Scoring.} Predictions must parse as \texttt{dI,aJ} with $I\geq0$ and $0\leq J<16$; otherwise all accuracy metrics count them as incorrect. The headline metric accepts bearing labels within one circular bin, not continuous angular error within $22.5^\circ$.}

\subsection{Mobile Manipulation Training}
\label{sec:app-vla-train}

\textbf{Training procedure.} All $\pi_{0.5}$ policies come from a single midtraining run of 100k steps. Its examples are conditioned on the task and the current subtask, and navigation examples sample between having a binned polar hint and having none (see below). The executor for the hierarchical policies with a nav hint needs no further training; we use the 85k-step checkpoint of this run. The other two policies continue from the 100k-step checkpoint for another 30k steps on the same mixture. The flat $\pi_{0.5}$ is trained without subtask conditioning, on the task alone. The executor of the no-hint hierarchical baseline is trained on subtasks without nav hints.

{We fully finetune the authors' generic XR-1-5B checkpoint \citep{team2026xiaomi} for 120k updates on the same 80/20 RoboCasa/MolmoSpaces mixture. All hierarchical XR-1 policies use this final checkpoint. The flat baseline receives another 10k updates on the same mixture with task-only conditioning, without subtasks or navigation hints. Our trained executor is distinct from the authors' released RoboCasa365 checkpoint used in the motivating experiment. We compare our trained XR-1 checkpoint to the author-released on in \appref{sec:app-xr1-flat-comparison}.}

\textbf{Executor data.} The mixture weights are defined over sampled action windows, not over trajectories or hours of data.
\begin{itemize}
    \item \textbf{RoboCasa (80\%).} Full human demonstrations from the RoboCasa365 pretraining tasks, including both their navigation and manipulation segments. Four tasks are excluded (TurnOffSimmeredSauceHeat, PreheatPot, RinseCuttingBoard and ScalePortioning), as are trajectories flagged by an automatic quality filter. Within RoboCasa, a task $t$ is sampled with probability proportional to $N_t^{0.4}$, where $N_t$ is its number of valid action windows; an episode is then sampled uniformly, and a window uniformly within it. This reduces the dominance of large tasks without making all tasks equally likely.
    \item \textbf{MolmoSpaces (20\%).} Object-directed navigation demonstrations from two collections, one of which biases initial placements toward targets that are occluded from the start. The two collections are pooled into a single navigation dataset. They are not restricted to cross-room navigation.
\end{itemize}
The data sources contain about 31k RoboCasa episodes across 296 tasks (27.1M valid windows) and about 48k MolmoSpaces episodes (8.4M valid windows).

\textbf{Executor inputs and targets.} Each training example is a chunk of 20 actions at 20\,Hz. Windows overlap, with anchors 50\,ms apart. RoboCasa examples use two external cameras and a wrist camera. MolmoSpaces provides two shoulder cameras, and its missing wrist camera is replaced by a masked placeholder. RoboCasa language is \texttt{Task: \{task\}. Subtask: \{subtask\}}, using the demonstration's subtask annotation; MolmoSpaces language is the navigation command. On navigation windows from both sources, half of the examples append a polar hint binned in the same way as the planner's output, and the rest have no hint. Non-navigation windows keep ordinary task and subtask conditioning. This describes midtraining; the flat and no-hint fine-tunes change only the conditioning, as described above.

\textbf{Planner fine-tuning.} Each tour-conditioned planner starts from its spatial checkpoint of \autoref{sec:spatial-study}: 10k steps, except 8k for CS, or Qwen3-VL-4B-Instruct for the stock planner. It is then fully fine-tuned to predict the next subtask. Training samples 80\% of examples from RoboCasa human demonstrations, paired with a tour of the scene, and 20\% from MolmoSpaces, where the direction and distance questions about a target are merged into one navigation subtask. The input is the tour, the current left-shoulder, right-shoulder and wrist images, and the prompt \texttt{Predict the next subtask. Task: \{instruction\}}. The target is the annotated subtask to complete from the current observation, as text. For navigation subtasks it includes the goal's distance, binned to one of $\{0.5, 1, 1.5, 2, 3, 4, 6\}$\,m, and its bearing in $22.5^\circ$ steps, e.g.\ \texttt{navigate to the plate (3.0 m, 0.39 rad)}. The tour is 16 distinct $256 \times 256$ views in chronological order. The loss is next-token cross-entropy on the answer tokens only; there are no pose, polar-regression or distillation losses, and any spatial heads kept from the upstream checkpoint are frozen and unused.

\textbf{Planner optimization.} All planners train for 25k updates with a global batch of 16 (400k examples), peak learning rate $10^{-5}$, no weight decay and gradient clipping at norm 1.0. The learning rate warms up over 100 updates and then follows a cosine schedule with a 100k-update horizon, so it is still about $8.5 \times 10^{-6}$ at 25k. Optimizer, scheduler and data order start fresh. The Q3D planner receives the same 16 tour views as posed RGB-D images, which are lifted to 3D points in the robot base frame (5\,cm voxel pooling, at most 4,096 points). All of its weights train, including its adapters, vision encoder and base anchor. The V3R planner keeps its CUT3R encoder frozen and trains its vision encoder, decoder and fusion layers.

\textbf{No-tour planner.} The no-hint hierarchical baseline (\autoref{sec:vla-experiments}) and the oracle policy (\autoref{sec:motivating-exp}) use a planner without tour conditioning. It is Qwen3-VL-4B-Instruct fine-tuned on RoboCasa alone to predict the next subtask, without navigation hints, from the current images and the task. We use its 25k-update checkpoint, trained with the optimization settings above.

%% file: 8.3-benchmark-details.tex
\section{Benchmark Details}
\label{sec:appendix-benchmark-details}

This appendix describes the benchmark from \autoref{sec:eval-protocol}: tasks (\appref{sec:app-bench-tasks}), layouts (\appref{sec:app-bench-layouts}), tours (\appref{sec:app-bench-tours}), episodes (\appref{sec:app-bench-protocol}) and metrics (\appref{sec:app-bench-metrics}).

\subsection{\texorpdfstring{Tasks}{Tasks}}
\label{sec:app-bench-tasks}

We use the ten RoboCasa365 composite tasks in \autoref{tab:app-bench-tasks}. Each has a kitchen phase, in which the robot manipulates objects at a kitchen fixture, followed by a delivery to the dining table, where a plate, tray or other receptacle is placed at reset. Tasks, objects and success criteria are unchanged from RoboCasa365; only the position of the dining table changes between settings.

\input{tables/app_bench_tasks}

\subsection{\texorpdfstring{Layouts}{Layouts}}
\label{sec:app-bench-layouts}

\texttt{Seen} uses the RoboCasa training kitchens that contain a dining counter, usually an island or peninsula inside the kitchen. For each of \texttt{Unseen-Easy} and \texttt{Unseen-Hard} we generate 10 new layouts by editing training kitchens (\autoref{fig:app-layout-lineage}). In \texttt{Unseen-Easy}, the dining table is moved into a new dining room connected to the kitchen by a doorway, and any kitchen island is removed so the dining-room table is the only dining counter. The kitchen fixtures are therefore familiar and the novelty is the floor plan. \texttt{Unseen-Hard} adds to each \texttt{Unseen-Easy} layout a third room, reached through its own doorway from the kitchen and holding a bare decoy table that copies the dining table. The decoy has normal visual and collision geometry but is excluded from RoboCasa's task fixtures, so it is never used for object placement or as a task goal. We checked every task reset in these layouts for connected, reachable floor in all rooms and for no task objects in the decoy room. All settings use RoboCasa's training object and visual-style splits.

\input{figures/layout_lineage}

\subsection{\texorpdfstring{Tours}{Tours}}
\label{sec:app-bench-tours}

Each tour is rendered from the episode's frozen start state with the robot hidden; no physics is stepped and nothing in the scene moves. A room-balanced coverage planner spreads candidate camera positions over each room's navigable floor. It greedily selects position--heading pairs that cover weighted object, fixture and boundary targets in each room, adds a required view that frames the dining table, and connects the views with navigable paths under a cap on per-frame heading change. Tours have 48 frames at 8\,fps, split evenly between the kitchen and dining room.

{Tours cover the kitchen and dining room, leaving the decoy room unexplored. They enforce a constraint that the camera must frame the task-relevant dining table. In \appref{sec:app-tour-ablations} we study whether tours that replace these task-informed objectives with task-agnostic things like scene coverage change the results. \autoref{fig:app-episode-anatomy} shows one tour per setting.}

\input{figures/episode_anatomy}

\subsection{\texorpdfstring{Episodes}{Episodes}}
\label{sec:app-bench-protocol}

Every episode has a saved simulator state, captured at the start of evaluation. The tour is rendered from a fresh reconstruction of this state, and evaluation restores the same state, so all methods start from identical scenes and see identical tours. Episodes are balanced over each task's supported layouts. Resets in which the task is already partly or fully solved are rejected using task predicates, never policy rollouts.
We evaluate for 20 episodes per task, for a total of 200 episodes, for all settings.

\subsection{\texorpdfstring{Metrics}{Metrics}}
\label{sec:app-bench-metrics}

Let $\mathcal{E}$ be the set of evaluated episodes and $\tau_e$ the task of episode $e$. Each task $\tau$ defines $P_\tau \geq 1$ independent placement goals (\autoref{tab:app-bench-tasks}), each satisfied when its object comes to rest at its target. Let $c_e \in \{0, \dots, P_{\tau_e}\}$ be the number of distinct placement goals satisfied at any step of episode $e$; if the episode succeeds, $c_e = P_{\tau_e}$. We report the success rate and the placement rate,
\begin{equation}
    \mathrm{SR} = \frac{1}{|\mathcal{E}|} \sum_{e \in \mathcal{E}} \mathbf{1}[\text{episode } e \text{ succeeds}], \qquad
    \mathrm{PR} = \frac{1}{|\mathcal{E}|} \sum_{e \in \mathcal{E}} \frac{c_e}{P_{\tau_e}},
\end{equation}
where success is RoboCasa's task success. PR weights every episode equally regardless of how many placements its task has: completing one of four placements in PackFoodByTemp contributes $0.25$. Because every task has the same number of episodes, PR is also the mean of the per-task placement rates. \autoref{sec:motivating-exp} and \autoref{sec:vla-experiments} report PR.

%% file: tables/app_bench_tasks.tex
\begin{table}[H]
    \centering
    \footnotesize
    \begin{tabularx}{\linewidth}{@{}l X c@{}}
        \toprule
        Task & Example instruction & Placements \\
        \midrule
        AlignSilverware & Take the fork and place it on the left side of the plate. Then take the spoon and place it on the right side of the plate. & 2 \\
        PackFoodByTemp & Place the cold items from the fridge in one tupperware on the dining counter. Place the warm items in the stove area in another tupperware. & 4 \\
        MatchCupAndDrink & There is a wine glass and glass cup on the dining counter. Place the wine bottle next to the wine glass and the juice bottle next to the glass cup. & 2 \\
        PrepareStoringLeftovers & Retrieve the tupperware and aluminum foil from the cabinet and place them on the dining counter near the plate. & 2 \\
        PrepareDrinkStation & There is a tray on the dining counter. Grab the cup, mug, and pitcher and place them on the tray. & 3 \\
        SetupWineGlasses & Retrieve the wine glasses from the counter and place one next to each plate. & 2 \\
        DeliverBrewedCoffee & Pick up the brewed coffee from the coffee machine and place it next to the breakfast plate on the dining counter. & 1 \\
        HotDogSetup & Move the hot dog bun to the plate on the dining table and place the condiment bottle next to that plate. Then take the sausage from the fridge and place it on the plate. & 3 \\
        DistributeChicken & Take the chicken drumsticks from the pan and place one on each plate on the dining counter. & 2 \\
        ServeSteak & Pick up the pan with the steak in it and place it on the dining table. Then place the steak on the plate. & 2 \\
        \bottomrule
    \end{tabularx}
    \caption{Benchmark tasks with example (shortened) instructions. \emph{Placements} is the number of independent placement goals $P_\tau$ used for the placement rate (\appref{sec:app-bench-metrics}).}
    \label{tab:app-bench-tasks}
\end{table}

%% file: figures/layout_lineage.tex
\begin{figure}[!htbp]
    \centering
    \includegraphics[width=\linewidth]{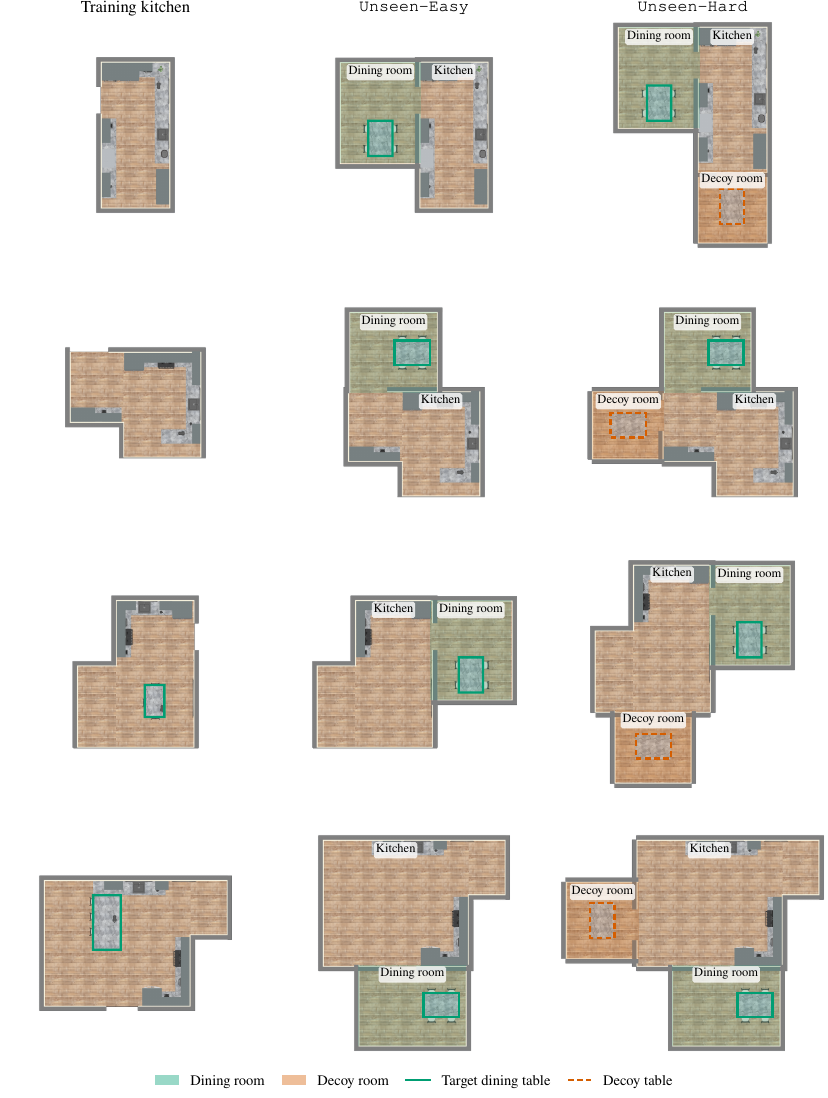}
    \caption{How the unseen layouts are built, shown for four of the 10 layout families. Each row starts from a training kitchen (left), moves the dining table into a new room (middle), and adds a decoy room (right).}
    \label{fig:app-layout-lineage}
\end{figure}

%% file: figures/episode_anatomy.tex
\begin{figure}[!htbp]
    \centering
    \includegraphics[width=\linewidth]{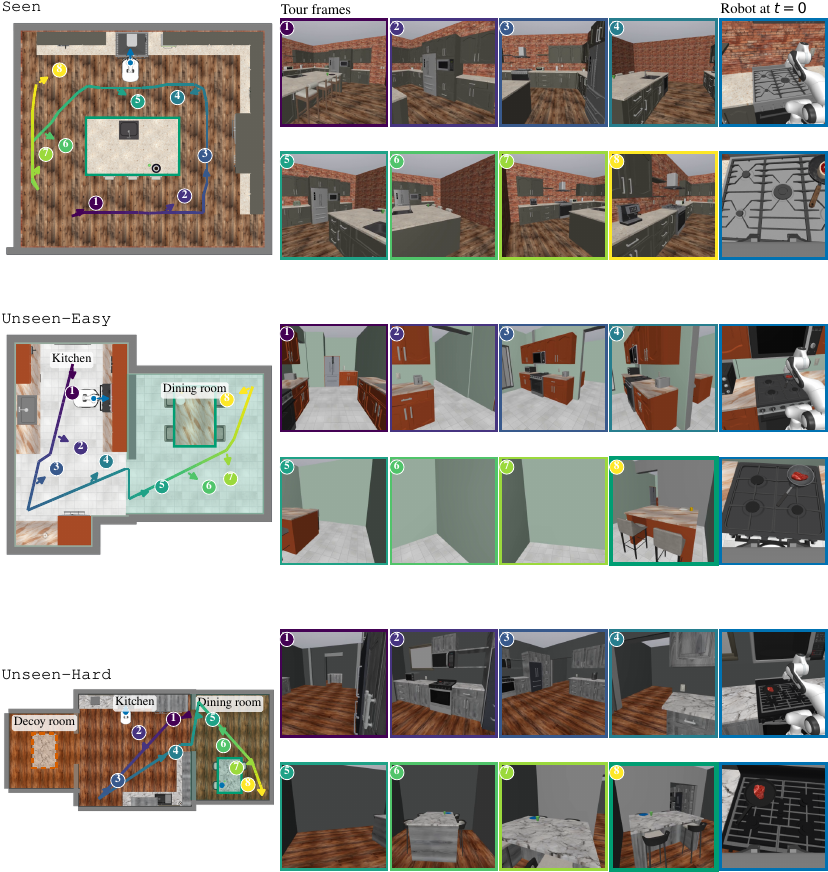}
    \caption{One episode per setting. \textbf{Left}: start state with the robot (blue) and the tour camera path coloured by time. \textbf{Middle}: tour frames numbered to match the path; the required dining-table view is outlined in green. \textbf{Right}: the robot's head and wrist cameras at $t{=}0$.}
    \label{fig:app-episode-anatomy}
\end{figure}

%% file: 8.4-experiment-details.tex
\section{Experiment Details}
\label{sec:appendix-experiment-details}

\subsection{Motivating Experiment Details}
\label{sec:appendix-motivating-experiment-details}

\textbf{Policies.} \autoref{sec:motivating-exp} compares {four} policies. All of them act through the same left-head, right-head and wrist cameras.
\begin{itemize}
    \item \textbf{$\pi_{0.5}$.} The flat policy of \appref{sec:app-vla-train}: the midtraining checkpoint at 100k steps, fine-tuned for 30k steps on the task instruction alone.
    \item \textbf{XR-1.} The released RoboCasa365 checkpoint of Xiaomi-Robotics-1 \citep{team2026xiaomi}, evaluated without fine-tuning. We use the authors' reference inference settings: 5 denoising steps, 4 history frames per camera and 16-action chunks. Actions are in RoboCasa365's native end-effector and base action space.
    \item \textbf{$\pi_{0.5}$ + oracle.} A hierarchical policy whose planner is the no-tour planner of \appref{sec:app-vla-train} and whose executor is the 85k-step midtraining checkpoint. The planner predicts each subtask from the current images and the task. Whenever it predicts a navigation subtask, the evaluator computes the ground-truth distance and bearing from the robot to the named target, bins them as in training, and appends them to the subtask before passing it to the executor.
    \item {\textbf{XR-1 + oracle.} The same planner and navigation oracle as $\pi_{0.5}$ + oracle, with the XR-1 executor of \Table{vla-headline}: XR-1 trained on our RoboCasa and MolmoSpaces mixture for 120k steps, not the released checkpoint. It uses XR-1's native action space and inference settings (5 denoising steps, 4 history frames per camera, 16-action chunks), with one action executed per control step so that every observation enters its history.}
\end{itemize}
The oracle supplies only the location of the goal. It does not choose the target: the planner can still name the wrong object or repeat a finished subtask. If the named target cannot be resolved in the scene, the subtask is passed on without a hint.

\textbf{Protocol and metrics.} Each policy is evaluated on the 200 \texttt{Seen} and 200 \texttt{Unseen-Hard} episodes of \autoref{sec:eval-protocol}, starting from the same saved initial states (\appref{sec:app-bench-protocol}), with each task's native step limit. We report the placement rate (\appref{sec:app-bench-metrics}). Distance travelled is the length of the mobile base's planar path over the recorded states of an episode, averaged over episodes. Time in the decoy room is the fraction of recorded states in which the base lies inside the decoy room's floor, averaged over \texttt{Unseen-Hard} episodes (\appref{sec:app-sota-trajectories}).

\subsection{Estimated Tour Geometry for Q3D}
\label{sec:app-qwen3d-est-geometry}

In the ``GT geometry'' row of \Table{vla-headline}, Q3D receives the simulator's tour depth and camera poses, which no other planner gets. The ``est.\ geometry'' row instead estimates them from RGB with Depth Anything 3 (DA3) \citep{lin2025depthanything3}. At the first observation, DA3 registers the tour views to the robot's cameras. During the episode, a SLAM-style module relocalizes the robot's camera views against a fixed DA3 reconstruction of the whole tour and corrects this registration. The robot's odometry is taken from the simulator. {Registration assumes known camera calibration and optimizes Sim(3) scale. Downstream query images remain native 2D, unlike upstream GT-Q3D's metric queries.} The estimates are not fitted to ground-truth tour depth or camera poses.

The remaining gap to ground-truth geometry in the unseen settings mostly comes from errors in the DA3 reconstruction itself, which relocalization cannot fix.

\subsection{\texorpdfstring{{Inference Details}}{Inference Details}}
\label{sec:app-inference-settings}

{\textbf{Planner--executor inference.} We uniformly select 16 chronological views over the full precomputed tour, including its endpoints. The original tours contain 48 stored frames; the selected RGB views remain fixed throughout an episode. At 20\,Hz simulation, the planner predicts a new subtask and navigation hint every 16 control steps (0.8\,s), starting at the first observation, rather than waiting for subtask completion. With $\pi_{0.5}$, the executor is queried once per 16-step action chunk and all 16 actions are executed before the next query. With XR-1, the executor receives each control-step observation to maintain its image history and internally refreshes its 16-action plan every 16 steps; the planner still refreshes every 16 steps. For Q3D, fixed tour RGB does not mean fixed robot-relative geometry: its geometric inputs are transformed to the current robot base frame as the robot moves, and the SLAM variant also refines registration online.}

{\textbf{Prompts and hints.} The planner receives \texttt{Predict the next subtask. Task: \{instruction\}}. Predicted navigation commands, including their polar hints, are passed directly to the executor. Manipulation commands use \texttt{Task: \{instruction\}. Subtask: \{subtask\}}.}

{\textbf{Observations and history.} The planner receives the current left-head, right-head and wrist-camera images in addition to the selected tour views. XR-1's executor uses four history observations per camera, spaced two control steps apart. Planner training inputs and polar-hint bins are specified in \autoref{sec:app-vla-train}.}

{\textbf{Action sampling and timing.} The $\pi_{0.5}$ executor uses ten flow-sampling steps and XR-1 uses five.}

\subsection{\texorpdfstring{{GPT-6 Astra Planner}}{GPT-6 Astra Planner}}
\label{sec:app-astra}

{We use GPT-6 Astra \citep{openai2026gpt6astra} without task-specific fine-tuning, with medium reasoning effort and a 2,048-token output budget. It receives the task, 16 tour views, current left-head, right-head and wrist RGB images, task-specific command templates, and the previous exchange and short memory. It predicts a subtask and, for navigation, distance and bearing estimates, which are quantized to the XR-1 executor's bins. It receives no depth, object coordinates or task-success signals.}

{The XR-1 executor and evaluation protocol are shared with the other methods. Astra replans every 128 control steps, rather than the fine-tuned planners' 16; XR-1 replans every 16 steps. Odometry rebases navigation hints between Astra decisions. Failed planner requests retain the previous valid command; before the first valid command, retries do not advance the simulator.}

{\textbf{Prompt.} The developer prompt below is shared across tasks except for the command templates, shown here for \texttt{MatchCupAndDrink}.}

\begin{lstlisting}[basicstyle=\ttfamily\footnotesize,breaklines=true,breakatwhitespace=true,breakautoindent=false,breakindent=0pt,columns=fullflexible,keepspaces=true,showstringspaces=false,frame=single,rulecolor=\color{black!25},backgroundcolor=\color{black!3},framesep=6pt,xleftmargin=7pt,xrightmargin=7pt]
You choose the next subtask for a RoboCasa robot. XR1 executes your command.

OBSERVATIONS
Use the task, scene tour, current robot-camera images, and recent history. The current images come from cameras mounted on the robot: left shoulder, right shoulder, and wrist. Use these onboard views together with the scene tour to infer the robot's current location and orientation in the scene. The tour shows the scene; the onboard views show the current execution state. Camera viewing directions are not necessarily aligned with the robot base. Previous commands are not proof that an action succeeded.

SUBTASK SELECTION
Choose one command from the task-specific templates below. Fill template slots using their allowed values or described visible-object names. These are available commands, not a required sequence: repeat or change the subtask based on visible progress.

Check that an object is held before transporting it. If the next manipulation is already within reach, choose that manipulation instead of more navigation.

NAVIGATION
A navigation decision must specify both:
1. The destination name in subtask, using the task's navigation template, for example: "navigate to the dining counter".
2. A metric hint in navigation, describing where to move to reach that same destination.

Choose a free-floor stopping location from which the next manipulation at the named destination is reachable. Estimate the displacement from the robot's CURRENT BASE to that stopping location:
- distance_m: straight-line distance in metres.
- bearing_deg: 0 forward, +90 left, -90 right, and 180 behind.

The bearing is relative to the robot base, not a camera, and is not the robot's desired final heading. Return physical values, not bin indices. Keep the destination name in subtask and the numeric hint in navigation; the wrapper combines them into the command sent to XR1.

OUTPUT
Return only JSON matching the supplied schema:
- subtask: one instantiated template, without explanations or numeric hints.
- navigation: distance_m and bearing_deg for navigation; otherwise null.
- evidence: one short visible observation supporting your choice.
- memory: brief progress and uncertainty to retain for the next check-in.

VALID SUBTASK TEMPLATES AND ALLOWED SLOT VALUES
[
  {
    "template": "grasp the {object}",
    "slots": {"object": ["wine bottle", "juice bottle"]},
    "described_slots": {}
  },
  {
    "template": "place the {object} on the dining counter",
    "slots": {"object": ["wine bottle", "juice bottle"]},
    "described_slots": {}
  },
  {
    "template": "navigate to the {destination}",
    "slots": {"destination": ["wine bottle", "juice bottle", "dining counter"]},
    "described_slots": {}
  }
]
\end{lstlisting}

%% file: 8.5-additional-results.tex
\section{Additional Results}
\label{sec:appendix-additional-results}

\subsection{\texorpdfstring{{Full-Task Success and Evaluation Uncertainty}}{Full-Task Success and Evaluation Uncertainty}}
\label{sec:app-outcome-uncertainty}

{\autoref{tab:app-placement-uncertainty} and \autoref{tab:app-success-uncertainty} report placement and full-task success rates with 95\% confidence intervals for the methods in \autoref{tab:vla-headline}.}

\input{tables/rebuttal_placement_uncertainty}
\input{tables/rebuttal_success_uncertainty}
\subsection{\texorpdfstring{{XR-1 results}}{XR-1 results}}
\label{sec:app-xr1-results}

{\autoref{tab:app-xr1-placement-uncertainty} and \autoref{tab:app-xr1-success-uncertainty} report placement and full-task success rates with 95\% layout-cluster bootstrap intervals.}

\input{tables/rebuttal_xr1_placement_uncertainty}
\input{tables/rebuttal_xr1_success_uncertainty}
\subsection{\texorpdfstring{{Per-Task Placement and Success Rates}}{Per-Task Placement and Success Rates}}
\label{sec:app-per-task-outcomes}

{\autoref{tab:app-per-task-seen}, \autoref{tab:app-per-task-easy} and \autoref{tab:app-per-task-hard} report per-task placement and full-task success rates for \texttt{Seen}, \texttt{Unseen-Easy} and \texttt{Unseen-Hard}, respectively.}

\input{tables/rebuttal_per_task_seen}
\input{tables/rebuttal_per_task_easy}
\input{tables/rebuttal_per_task_hard}

\subsection{\texorpdfstring{{Tour Framing and Room-Coverage Ablations}}{Tour Framing and Room-Coverage Ablations}}
\label{sec:app-tour-ablations}

{We vary the tour sampling algorithm for six planners with the XR-1 executor of \autoref{sec:app-xr1-results}, keeping their checkpoints and the 200 saved initial states per setting fixed.}

{For cross-room tours, coverage requires geometric visibility of at least 90\% of the weighted fixture, object and boundary targets in each toured room. Every fixture and object has weight 3, and each boundary marker has weight 1, without preferential weighting of the task goal.}

{First, we remove the mandatory destination-table-framing view from the existing coverage planner while retaining its ordinary object, fixture and boundary coverage objectives and room selection. These tours retain 48 stored frames; \texttt{Unseen-Easy} and \texttt{Unseen-Hard} tours still cover the kitchen and dining room. \autoref{tab:app-tour-framing} compares placement rates against the original tours.}

{Second, in \texttt{Unseen-Hard} we include the decoy room and allocate 24 stored frames to each of the three rooms, yielding 72-frame tours without mandatory table framing (\autoref{tab:app-tour-room-coverage}). Every condition supplies 16 uniformly selected, distinct views to the planner, fixed throughout the episode. The longer all-room tour changes both coverage and source-tour length; no matched-length two-room evaluation was run. Ordinary semantic coverage objectives remain, so these are framing and room-coverage ablations, not a fully task-neutral tour generator.}

\input{tables/rebuttal_tour_framing}
\input{tables/rebuttal_tour_coverage}
\subsection{\texorpdfstring{{Flat XR-1 Checkpoint Comparison}}{Flat XR-1 Checkpoint Comparison}}
\label{sec:app-xr1-flat-comparison}

{We compare the authors' released RoboCasa365 XR-1 checkpoint \citep{team2026xiaomi}, used in the motivating experiment, with our flat baseline from \Table{vla-headline}. Our baseline shares the hierarchical XR-1 executor's 120k-step midtraining on the 80/20 RoboCasa/MolmoSpaces mixture, followed by 10k task-only, no-hint updates. Both flat policies receive only the task instruction, without a planner or tour, and are evaluated on the same 200 saved starts per setting.}

\begin{table}[H]
    \centering
    \footnotesize
    \caption{{Placement rate (\%) of the two flat XR-1 checkpoints.}}
    \label{tab:app-xr1-flat-comparison}
    \begin{tabular}{lccc}
        \toprule
        {Checkpoint} & {\texttt{Seen}} & {\texttt{Unseen-Easy}} & {\texttt{Unseen-Hard}} \\
        \midrule
        {Authors' released RoboCasa365} & {80.2} & {37.1} & {24.2} \\
        {Our mixed-data midtrain + task-only finetune} & {63.3} & {43.2} & {19.5} \\
        \bottomrule
    \end{tabular}
\end{table}

{The released checkpoint performs better on \texttt{Seen} and \texttt{Unseen-Hard}, while ours performs better on \texttt{Unseen-Easy}. We use our checkpoint in \Table{vla-headline} to share the midtraining lineage and data mixture with the hierarchical XR-1 methods.}

\subsection{\texorpdfstring{Trajectory Visualizations}{Trajectory Visualizations}}
\label{sec:app-sota-trajectories}

\autoref{fig:app-sota-trajectories} shows where XR-1 and $\pi_{0.5}$ + oracle drive the mobile base in \texttt{Unseen-Hard} episodes of the motivating experiment (\autoref{sec:motivating-exp}).

We select 12 episodes from random candidate samples to match the full evaluation's mean placement rate and time in the decoy room for both policies. Both policies are shown on the same selected episodes.

\input{figures/sota_trajectories}

\noindent\begin{minipage}{\textwidth}
\subsection{Studying Astra's Navigation Hints}
\label{sec:app-astra-nav-hints}

\autoref{fig:app-astra-nav-hints} compares estimated navigation hints from GPT-6 Astra (\appref{sec:app-astra}) and estimated-geometry Qwen3D with the same XR-1 executor, visualizing how they change each time the planner recomputes them. In this example, Astra's predicted endpoints shift across the kitchen and decoy room, while Qwen3D's remain near the dining table. Qwen3D completes the delivery while Astra makes no placement before reaching the task horizon.

\input{figures/astra_nav_hints}
\end{minipage}\par

\noindent\begin{minipage}{\textwidth}
\subsection{\texorpdfstring{VSI-Bench Validation of Reimplemented Recipes}{VSI-Bench Validation of Reimplemented Recipes}}
\label{sec:app-vsibench}

To verify that our reimplementations of the implicit recipes in \autoref{sec:spatial-study-architectures} are faithful, we evaluate them on VSI-Bench \citep{yang2024think}, where the original methods report results. We train CS and CP variants of Qwen3-VL-4B on VSI-590K alone and evaluate zero-shot on all 5,130 questions with 64 frames per video. Our CS recipe improves the stock model from 58.4 to 71.1, exceeding the published Cambrian-S-7B trained on the same data (69.2). Adding pose supervision raises accuracy to 71.7, within 1.4 points of the published Cambrian-P at the same frame budget (\Table{app-vsibench}).

\input{tables/app_vsibench}
\end{minipage}\par

\noindent\begin{minipage}{\textwidth}
\subsection{Multiple Labels per Tour}
\label{sec:app-multilabel}

Since processing long video context is so expensive, we study the effects of including \textbf{multiple labels per context}, increasing supervision density, in \autoref{tab:spatial-labels}. We train the CP model with 1 and 6 labels per spatial context under a fixed gradient step budget and  find that it improves accuracy on every split, especially RoboCasa (\autoref{tab:spatial-labels}).

\input{tables/spatial_labels}
\end{minipage}\par

\noindent\begin{minipage}{\textwidth}
\subsection{\texorpdfstring{{Paired Method Comparisons}}{Paired Method Comparisons}}
\label{sec:app-paired-significance}

{\autoref{tab:app-paired-significance} tests whether estimated-geometry Q3D differs from each comparison method on \texttt{Unseen-Hard}, separately for each executor and metric. Each test pairs methods on the same episodes and swaps their labels for whole layouts, keeping all episodes from a layout together. We report two-sided permutation-test $p$-values with Holm correction across the seven comparisons in each column.}

{For the $\pi_{0.5}$ executor, the Q3D planner has placement-rate improvements over non-privileged comparison planners with adjusted $p$-values up to 0.18, but the full-task success comparisons have adjusted $p$-values of 1.00. With the XR-1 executor, the Q3D planner achieves consistent improvements over all non-privileged comparison planners.}

\input{tables/rebuttal_paired_significance}
\end{minipage}\par

%% file: tables/rebuttal_placement_uncertainty.tex
\begin{table}[H]
    \centering
    \footnotesize
    \setlength{\tabcolsep}{4pt}
    \caption{{Placement rate (\%) for all methods in \autoref{tab:vla-headline}. Each cell gives the point estimate and its 95\% layout-cluster bootstrap interval. Each setting contains 200 paired episodes (20 per task); all methods use the $\pi_{0.5}$ executor. GT geometry is privileged.}}
    \label{tab:app-placement-uncertainty}
    \begin{tabular}{lccc}
        \toprule
        {Method} & {\texttt{Seen}} & {\texttt{Unseen-Easy}} & {\texttt{Unseen-Hard}} \\
        \midrule
        {Flat $\pi_{0.5}$} & {41.6 [37.3, 45.9]} & {20.4 [16.2, 24.5]} & {10.9 [7.2, 15.0]} \\
        {Hier.\ $\pi_{0.5}$, no nav hint} & {38.9 [34.4, 43.6]} & {21.3 [17.4, 26.3]} & {13.0 [8.4, 18.0]} \\
        {Stock Qwen3-VL-4B} & {30.8 [26.5, 35.5]} & {23.6 [19.2, 27.8]} & {13.6 [9.2, 18.0]} \\
        {CS} & {33.9 [28.9, 39.0]} & {18.9 [13.9, 23.9]} & {13.0 [9.5, 17.0]} \\
        {CP} & {38.1 [32.6, 43.4]} & {26.7 [22.4, 31.4]} & {17.8 [13.1, 22.3]} \\
        {V3R} & {36.7 [32.3, 41.5]} & {26.9 [24.0, 29.9]} & {18.6 [12.4, 25.0]} \\
        {Q3D, est.\ geometry} & {37.0 [32.0, 42.3]} & {27.6 [21.9, 32.8]} & {24.8 [19.5, 30.0]} \\
        \midrule
        {Q3D, GT geometry} & {36.3 [31.5, 41.2]} & {34.4 [28.9, 39.7]} & {32.5 [28.2, 36.6]} \\
        \bottomrule
    \end{tabular}
\end{table}

%% file: tables/rebuttal_success_uncertainty.tex
\begin{table}[H]
    \centering
    \footnotesize
    \setlength{\tabcolsep}{4pt}
    \caption{{Full-task success rate (\%) for all methods in \autoref{tab:vla-headline}. Each cell gives the point estimate and its 95\% layout-cluster bootstrap interval. Each setting contains 200 paired episodes (20 per task); all methods use the $\pi_{0.5}$ executor. GT geometry is privileged.}}
    \label{tab:app-success-uncertainty}
    \begin{tabular}{lccc}
        \toprule
        {Method} & {\texttt{Seen}} & {\texttt{Unseen-Easy}} & {\texttt{Unseen-Hard}} \\
        \midrule
        {Flat $\pi_{0.5}$} & {9.5 [6.0, 13.2]} & {5.5 [3.0, 8.2]} & {2.0 [0.5, 3.5]} \\
        {Hier.\ $\pi_{0.5}$, no nav hint} & {10.0 [5.9, 14.7]} & {5.0 [1.5, 9.0]} & {3.0 [0.5, 5.5]} \\
        {Stock Qwen3-VL-4B} & {4.5 [1.5, 8.2]} & {4.0 [1.0, 7.2]} & {2.0 [0.0, 5.0]} \\
        {CS} & {4.5 [1.9, 7.8]} & {3.5 [1.5, 5.5]} & {1.0 [0.0, 2.5]} \\
        {CP} & {7.5 [4.2, 11.2]} & {3.5 [1.0, 6.5]} & {4.0 [2.0, 6.5]} \\
        {V3R} & {6.0 [3.0, 9.5]} & {5.0 [2.0, 8.1]} & {1.5 [0.0, 3.0]} \\
        {Q3D, est.\ geometry} & {4.0 [1.6, 6.7]} & {4.5 [2.9, 6.3]} & {4.0 [1.0, 7.5]} \\
        \midrule
        {Q3D, GT geometry} & {6.5 [3.7, 9.5]} & {6.5 [3.1, 9.8]} & {6.0 [3.5, 9.0]} \\
        \bottomrule
    \end{tabular}
\end{table}

%% file: tables/rebuttal_xr1_placement_uncertainty.tex
\begin{table}[H]
    \centering
    \footnotesize
    \setlength{\tabcolsep}{4pt}
    \caption{{Placement rate (\%) with the XR-1 executor. Each cell gives the point estimate and its 95\% layout-cluster bootstrap interval (50,000 resamples). Each setting contains 200 paired episodes (20 per task). GT geometry is privileged.}}
    \label{tab:app-xr1-placement-uncertainty}
    \begin{tabular}{lccc}
        \toprule
        {Method} & {\texttt{Seen}} & {\texttt{Unseen-Easy}} & {\texttt{Unseen-Hard}} \\
        \midrule
        {Flat XR-1} & {63.3 [57.4, 68.8]} & {43.2 [36.7, 49.3]} & {19.5 [15.5, 23.6]} \\
        {Hier.\ XR-1, no nav hint} & {68.9 [64.2, 73.2]} & {44.0 [37.9, 50.0]} & {18.4 [13.6, 23.0]} \\
        {Stock Qwen3-VL-4B} & {62.5 [57.3, 67.4]} & {41.3 [36.4, 46.3]} & {25.7 [20.2, 31.2]} \\
        {CS} & {66.4 [61.5, 70.9]} & {37.5 [29.1, 45.0]} & {15.9 [9.9, 23.5]} \\
        {CP} & {67.0 [61.2, 72.3]} & {45.0 [37.8, 50.0]} & {25.6 [19.6, 31.4]} \\
        {V3R} & {68.3 [63.1, 72.8]} & {49.0 [43.2, 54.3]} & {23.4 [18.7, 28.3]} \\
        {Q3D, est.\ geometry} & {70.8 [65.9, 75.1]} & {49.1 [41.9, 57.3]} & {49.6 [43.4, 55.2]} \\
        \midrule
        {Q3D, GT geometry} & {69.3 [64.4, 74.0]} & {57.3 [51.9, 62.5]} & {54.6 [50.2, 58.8]} \\
        \bottomrule
    \end{tabular}
\end{table}

%% file: tables/rebuttal_xr1_success_uncertainty.tex
\begin{table}[H]
    \centering
    \footnotesize
    \setlength{\tabcolsep}{4pt}
    \caption{{Full-task success rate (\%) with the XR-1 executor. Each cell gives the point estimate and its 95\% layout-cluster bootstrap interval (50,000 resamples). Each setting contains 200 paired episodes (20 per task). GT geometry is privileged.}}
    \label{tab:app-xr1-success-uncertainty}
    \begin{tabular}{lccc}
        \toprule
        {Method} & {\texttt{Seen}} & {\texttt{Unseen-Easy}} & {\texttt{Unseen-Hard}} \\
        \midrule
        {Flat XR-1} & {27.0 [20.5, 34.1]} & {12.5 [8.5, 15.9]} & {4.0 [1.0, 7.5]} \\
        {Hier.\ XR-1, no nav hint} & {35.0 [29.1, 40.8]} & {11.0 [6.0, 16.1]} & {2.0 [0.5, 3.5]} \\
        {Stock Qwen3-VL-4B} & {28.0 [22.4, 33.5]} & {9.5 [5.4, 14.1]} & {6.0 [3.0, 9.0]} \\
        {CS} & {29.5 [23.1, 35.9]} & {7.5 [4.6, 10.1]} & {3.5 [1.0, 6.5]} \\
        {CP} & {29.0 [23.8, 34.3]} & {12.5 [8.8, 16.3]} & {6.5 [3.0, 10.5]} \\
        {V3R} & {31.5 [25.4, 37.9]} & {12.5 [8.0, 16.8]} & {5.0 [1.5, 9.0]} \\
        {Q3D, est.\ geometry} & {29.5 [24.3, 34.8]} & {17.5 [12.8, 22.6]} & {18.5 [14.0, 23.5]} \\
        \midrule
        {Q3D, GT geometry} & {33.0 [26.5, 39.3]} & {18.0 [14.4, 21.9]} & {17.0 [13.0, 21.5]} \\
        \bottomrule
    \end{tabular}
\end{table}

%% file: tables/rebuttal_per_task_seen.tex
\begin{table}[H]
    \centering
    \scriptsize
    \setlength{\tabcolsep}{2.5pt}
    \caption{{Per-task placement rate / full-task success rate (\%) in \texttt{Seen}, with 20 identical saved starts per task and method. Flat and no-hint methods use $\pi_{0.5}$; Stock denotes the stock Qwen3-VL-4B planner. Q3D GT uses privileged geometry.}}
    \label{tab:app-per-task-seen}
    \begin{tabular}{lcccccccc}
        \toprule
        {Task} & {Flat} & {No hint} & {Stock} & {CS} & {CP} & {V3R} & {\makecell{Q3D\\est.}} & {\makecell{Q3D\\GT}} \\
        \midrule
        {\makecell[l]{Align\\Silverware}} & {50.0 / 0.0} & {50.0 / 0.0} & {40.0 / 0.0} & {47.5 / 0.0} & {47.5 / 0.0} & {42.5 / 0.0} & {55.0 / 0.0} & {52.5 / 5.0} \\
        {\makecell[l]{PackFood\\ByTemp}} & {52.5 / 0.0} & {36.3 / 0.0} & {20.0 / 0.0} & {21.3 / 0.0} & {30.0 / 0.0} & {36.3 / 0.0} & {27.5 / 0.0} & {31.3 / 0.0} \\
        {\makecell[l]{MatchCup\\AndDrink}} & {30.0 / 0.0} & {17.5 / 0.0} & {35.0 / 0.0} & {42.5 / 0.0} & {52.5 / 0.0} & {45.0 / 0.0} & {47.5 / 0.0} & {42.5 / 5.0} \\
        {\makecell[l]{PrepareStoring\\Leftovers}} & {17.5 / 0.0} & {22.5 / 5.0} & {10.0 / 0.0} & {12.5 / 0.0} & {12.5 / 0.0} & {15.0 / 0.0} & {12.5 / 5.0} & {10.0 / 0.0} \\
        {\makecell[l]{PrepareDrink\\Station}} & {30.0 / 5.0} & {35.0 / 5.0} & {33.3 / 0.0} & {35.0 / 0.0} & {41.7 / 0.0} & {33.3 / 0.0} & {35.0 / 0.0} & {33.3 / 0.0} \\
        {\makecell[l]{SetupWine\\Glasses}} & {45.0 / 0.0} & {32.5 / 0.0} & {22.5 / 0.0} & {25.0 / 0.0} & {25.0 / 0.0} & {30.0 / 0.0} & {25.0 / 0.0} & {30.0 / 0.0} \\
        {\makecell[l]{DeliverBrewed\\Coffee}} & {70.0 / 40.0} & {70.0 / 45.0} & {35.0 / 15.0} & {50.0 / 20.0} & {60.0 / 40.0} & {55.0 / 25.0} & {35.0 / 5.0} & {35.0 / 0.0} \\
        {HotDogSetup} & {23.3 / 0.0} & {20.0 / 0.0} & {30.0 / 0.0} & {20.0 / 0.0} & {26.7 / 0.0} & {20.0 / 0.0} & {25.0 / 0.0} & {23.3 / 0.0} \\
        {\makecell[l]{Distribute\\Chicken}} & {52.5 / 20.0} & {50.0 / 10.0} & {32.5 / 0.0} & {35.0 / 10.0} & {42.5 / 10.0} & {32.5 / 0.0} & {50.0 / 5.0} & {32.5 / 0.0} \\
        {ServeSteak} & {45.0 / 30.0} & {55.0 / 35.0} & {50.0 / 30.0} & {50.0 / 15.0} & {42.5 / 25.0} & {57.5 / 35.0} & {57.5 / 25.0} & {72.5 / 55.0} \\
        \midrule
        {Mean} & {41.6 / 9.5} & {38.9 / 10.0} & {30.8 / 4.5} & {33.9 / 4.5} & {38.1 / 7.5} & {36.7 / 6.0} & {37.0 / 4.0} & {36.3 / 6.5} \\
        \bottomrule
    \end{tabular}
\end{table}

%% file: tables/rebuttal_per_task_easy.tex
\begin{table}[H]
    \centering
    \scriptsize
    \setlength{\tabcolsep}{2.5pt}
    \caption{{Per-task placement rate / full-task success rate (\%) in \texttt{Unseen-Easy}, with 20 identical saved starts per task and method. Flat and no-hint methods use $\pi_{0.5}$; Stock denotes the stock Qwen3-VL-4B planner. Q3D GT uses privileged geometry.}}
    \label{tab:app-per-task-easy}
    \begin{tabular}{lcccccccc}
        \toprule
        {Task} & {Flat} & {No hint} & {Stock} & {CS} & {CP} & {V3R} & {\makecell{Q3D\\est.}} & {\makecell{Q3D\\GT}} \\
        \midrule
        {\makecell[l]{Align\\Silverware}} & {7.5 / 0.0} & {10.0 / 0.0} & {35.0 / 0.0} & {40.0 / 0.0} & {42.5 / 0.0} & {40.0 / 0.0} & {42.5 / 0.0} & {45.0 / 0.0} \\
        {\makecell[l]{PackFood\\ByTemp}} & {6.3 / 0.0} & {6.3 / 0.0} & {7.5 / 0.0} & {17.5 / 0.0} & {10.0 / 0.0} & {16.3 / 0.0} & {18.8 / 0.0} & {28.8 / 0.0} \\
        {\makecell[l]{MatchCup\\AndDrink}} & {17.5 / 0.0} & {25.0 / 0.0} & {37.5 / 0.0} & {15.0 / 0.0} & {32.5 / 0.0} & {35.0 / 0.0} & {32.5 / 0.0} & {52.5 / 10.0} \\
        {\makecell[l]{PrepareStoring\\Leftovers}} & {12.5 / 0.0} & {12.5 / 0.0} & {0.0 / 0.0} & {7.5 / 0.0} & {2.5 / 0.0} & {12.5 / 0.0} & {12.5 / 0.0} & {10.0 / 0.0} \\
        {\makecell[l]{PrepareDrink\\Station}} & {21.7 / 0.0} & {11.7 / 0.0} & {15.0 / 0.0} & {13.3 / 0.0} & {21.7 / 0.0} & {8.3 / 0.0} & {15.0 / 0.0} & {16.7 / 5.0} \\
        {\makecell[l]{SetupWine\\Glasses}} & {25.0 / 0.0} & {25.0 / 0.0} & {20.0 / 0.0} & {5.0 / 0.0} & {20.0 / 0.0} & {22.5 / 0.0} & {15.0 / 0.0} & {22.5 / 0.0} \\
        {\makecell[l]{DeliverBrewed\\Coffee}} & {55.0 / 45.0} & {50.0 / 35.0} & {40.0 / 25.0} & {25.0 / 15.0} & {40.0 / 15.0} & {45.0 / 20.0} & {55.0 / 25.0} & {60.0 / 25.0} \\
        {HotDogSetup} & {8.3 / 0.0} & {15.0 / 0.0} & {13.3 / 0.0} & {13.3 / 0.0} & {15.0 / 0.0} & {11.7 / 0.0} & {20.0 / 0.0} & {23.3 / 0.0} \\
        {\makecell[l]{Distribute\\Chicken}} & {30.0 / 0.0} & {22.5 / 0.0} & {35.0 / 0.0} & {22.5 / 0.0} & {30.0 / 0.0} & {30.0 / 0.0} & {32.5 / 0.0} & {42.5 / 0.0} \\
        {ServeSteak} & {20.0 / 10.0} & {35.0 / 15.0} & {32.5 / 15.0} & {30.0 / 20.0} & {52.5 / 20.0} & {47.5 / 30.0} & {32.5 / 20.0} & {42.5 / 25.0} \\
        \midrule
        {Mean} & {20.4 / 5.5} & {21.3 / 5.0} & {23.6 / 4.0} & {18.9 / 3.5} & {26.7 / 3.5} & {26.9 / 5.0} & {27.6 / 4.5} & {34.4 / 6.5} \\
        \bottomrule
    \end{tabular}
\end{table}

%% file: tables/rebuttal_per_task_hard.tex
\begin{table}[H]
    \centering
    \scriptsize
    \setlength{\tabcolsep}{2.5pt}
    \caption{{Per-task placement rate / full-task success rate (\%) in \texttt{Unseen-Hard}, with 20 identical saved starts per task and method. Flat and no-hint methods use $\pi_{0.5}$; Stock denotes the stock Qwen3-VL-4B planner. Q3D GT uses privileged geometry.}}
    \label{tab:app-per-task-hard}
    \begin{tabular}{lcccccccc}
        \toprule
        {Task} & {Flat} & {No hint} & {Stock} & {CS} & {CP} & {V3R} & {\makecell{Q3D\\est.}} & {\makecell{Q3D\\GT}} \\
        \midrule
        {\makecell[l]{Align\\Silverware}} & {10.0 / 0.0} & {5.0 / 0.0} & {15.0 / 0.0} & {15.0 / 0.0} & {12.5 / 0.0} & {20.0 / 0.0} & {35.0 / 0.0} & {50.0 / 0.0} \\
        {\makecell[l]{PackFood\\ByTemp}} & {5.0 / 0.0} & {3.8 / 0.0} & {11.3 / 0.0} & {6.3 / 0.0} & {12.5 / 0.0} & {12.5 / 0.0} & {6.3 / 0.0} & {22.5 / 0.0} \\
        {\makecell[l]{MatchCup\\AndDrink}} & {7.5 / 0.0} & {5.0 / 0.0} & {20.0 / 0.0} & {17.5 / 0.0} & {20.0 / 0.0} & {22.5 / 0.0} & {40.0 / 0.0} & {30.0 / 0.0} \\
        {\makecell[l]{PrepareStoring\\Leftovers}} & {7.5 / 5.0} & {5.0 / 0.0} & {7.5 / 0.0} & {0.0 / 0.0} & {5.0 / 0.0} & {2.5 / 0.0} & {2.5 / 0.0} & {5.0 / 0.0} \\
        {\makecell[l]{PrepareDrink\\Station}} & {13.3 / 0.0} & {6.7 / 0.0} & {3.3 / 0.0} & {10.0 / 0.0} & {8.3 / 0.0} & {10.0 / 0.0} & {18.3 / 0.0} & {23.3 / 0.0} \\
        {\makecell[l]{SetupWine\\Glasses}} & {15.0 / 0.0} & {17.5 / 0.0} & {12.5 / 0.0} & {7.5 / 0.0} & {12.5 / 0.0} & {7.5 / 0.0} & {17.5 / 0.0} & {22.5 / 0.0} \\
        {\makecell[l]{DeliverBrewed\\Coffee}} & {20.0 / 5.0} & {40.0 / 15.0} & {25.0 / 15.0} & {25.0 / 5.0} & {35.0 / 5.0} & {40.0 / 5.0} & {45.0 / 15.0} & {55.0 / 30.0} \\
        {HotDogSetup} & {3.3 / 0.0} & {10.0 / 0.0} & {16.7 / 0.0} & {8.3 / 0.0} & {5.0 / 0.0} & {8.3 / 0.0} & {13.3 / 0.0} & {21.7 / 0.0} \\
        {\makecell[l]{Distribute\\Chicken}} & {12.5 / 0.0} & {17.5 / 0.0} & {10.0 / 0.0} & {27.5 / 0.0} & {27.5 / 5.0} & {25.0 / 0.0} & {30.0 / 5.0} & {35.0 / 0.0} \\
        {ServeSteak} & {15.0 / 10.0} & {20.0 / 15.0} & {15.0 / 5.0} & {12.5 / 5.0} & {40.0 / 30.0} & {37.5 / 10.0} & {40.0 / 20.0} & {60.0 / 30.0} \\
        \midrule
        {Mean} & {10.9 / 2.0} & {13.0 / 3.0} & {13.6 / 2.0} & {13.0 / 1.0} & {17.8 / 4.0} & {18.6 / 1.5} & {24.8 / 4.0} & {32.5 / 6.0} \\
        \bottomrule
    \end{tabular}
\end{table}

%% file: tables/rebuttal_tour_framing.tex
\begin{table}[H]
    \centering
    \footnotesize
    \setlength{\tabcolsep}{3pt}
    \caption{{Placement rate (\%) with the XR-1 executor, with and without mandatory destination-table framing. Each setting uses the same 200 saved starts per method and tour condition. $\Delta$ is the percentage-point change from the original tour, computed before rounding. GT geometry is privileged.}}
    \label{tab:app-tour-framing}
    \begin{tabular}{lccccccccc}
        \toprule
        {Method} & \multicolumn{3}{c}{{\texttt{Seen}}} & \multicolumn{3}{c}{{\texttt{Unseen-Easy}}} & \multicolumn{3}{c}{{\texttt{Unseen-Hard}}} \\
        \cmidrule(lr){2-4} \cmidrule(lr){5-7} \cmidrule(lr){8-10}
        {} & {\makecell{With\\framing}} & {\makecell{Without\\framing}} & {$\Delta$} & {\makecell{With\\framing}} & {\makecell{Without\\framing}} & {$\Delta$} & {\makecell{With\\framing}} & {\makecell{Without\\framing}} & {$\Delta$} \\
        \midrule
        {Stock Qwen3-VL-4B} & {62.5} & {63.8} & {+1.3} & {41.3} & {39.6} & {-1.7} & {25.7} & {21.8} & {-3.9} \\
        {CS} & {66.4} & {67.0} & {+0.6} & {37.5} & {42.0} & {+4.4} & {15.9} & {18.0} & {+2.1} \\
        {CP} & {67.0} & {69.5} & {+2.5} & {45.0} & {45.8} & {+0.8} & {25.6} & {23.6} & {-2.0} \\
        {V3R} & {68.3} & {66.0} & {-2.3} & {49.0} & {51.8} & {+2.8} & {23.4} & {27.3} & {+3.9} \\
        {Q3D, est.\ geometry} & {70.8} & {68.0} & {-2.8} & {49.1} & {53.7} & {+4.5} & {49.6} & {50.3} & {+0.7} \\
        \midrule
        {Q3D, GT geometry} & {69.3} & {70.5} & {+1.1} & {57.3} & {58.3} & {+1.0} & {54.6} & {52.9} & {-1.8} \\
        \bottomrule
    \end{tabular}
\end{table}

%% file: tables/rebuttal_tour_coverage.tex
\begin{table}[H]
    \centering
    \footnotesize
    \setlength{\tabcolsep}{4pt}
    \caption{{Tour coverage ablation in \texttt{Unseen-Hard} with XR-1. Each cell reports placement rate (\%). All three conditions use the same 200 saved starts. Two-room tours store 48 frames; all-room tours store 72. All supply 16 selected views. $\Delta$ is the percentage-point change from the original two-room tour, computed before rounding. GT geometry is privileged.}}
    \label{tab:app-tour-room-coverage}
    \begin{tabular}{lccccc}
        \toprule
        {Planner} & {\makecell{Original\\two rooms}} & {\makecell{No framing\\two rooms}} & {$\Delta$} & {\makecell{No framing\\all rooms}} & {$\Delta$} \\
        \midrule
        {Stock Qwen3-VL-4B} & {25.7} & {21.8} & {-3.9} & {23.0} & {-2.8} \\
        {CS} & {15.9} & {18.0} & {+2.1} & {15.4} & {-0.5} \\
        {CP} & {25.6} & {23.6} & {-2.0} & {21.3} & {-4.3} \\
        {V3R} & {23.4} & {27.3} & {+3.9} & {17.9} & {-5.5} \\
        {Q3D, est.\ geometry} & {49.6} & {50.3} & {+0.7} & {46.7} & {-3.0} \\
        \midrule
        {Q3D, GT geometry} & {54.6} & {52.9} & {-1.8} & {57.3} & {+2.7} \\
        \bottomrule
    \end{tabular}
\end{table}

%% file: figures/sota_trajectories.tex
\begin{figure}[H]
    \centering
    \includegraphics[width=\linewidth,height=0.74\textheight,keepaspectratio]{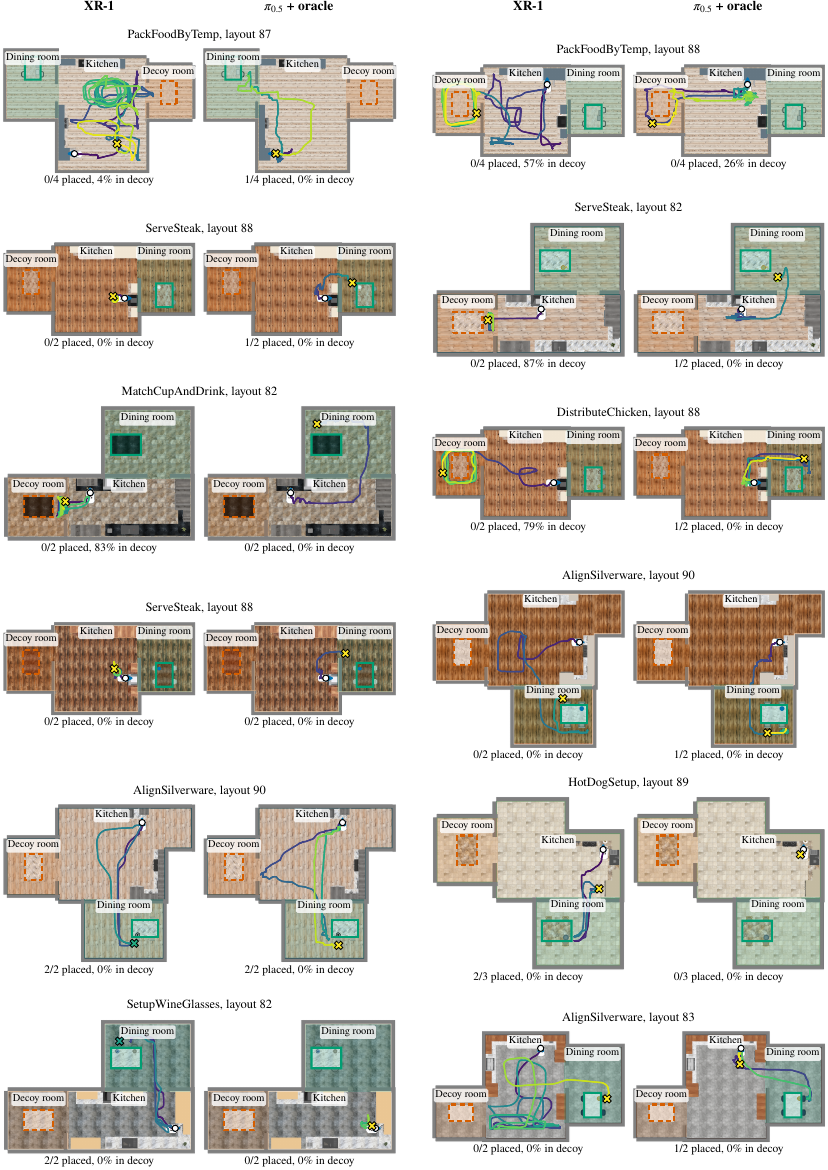}
    \caption{Base paths of XR-1 and $\pi_{0.5}$ + oracle in 12 \texttt{Unseen-Hard} episodes sampled uniformly at random and selected to be representative of the full evaluation (\appref{sec:app-sota-trajectories}). Both policies start each episode from the same saved state. Paths are coloured by the fraction of the task's time limit elapsed, from dark (start) to light (time limit); the circle marks the start and the cross the final position. The dining table is outlined in solid green and the decoy table in dashed orange. Below each panel are the placements completed and the percentage of the episode spent in the decoy room.}
    \label{fig:app-sota-trajectories}
\end{figure}

%% file: figures/astra_nav_hints.tex
\begin{figure}[H]
    \centering
    \includegraphics[width=\linewidth]{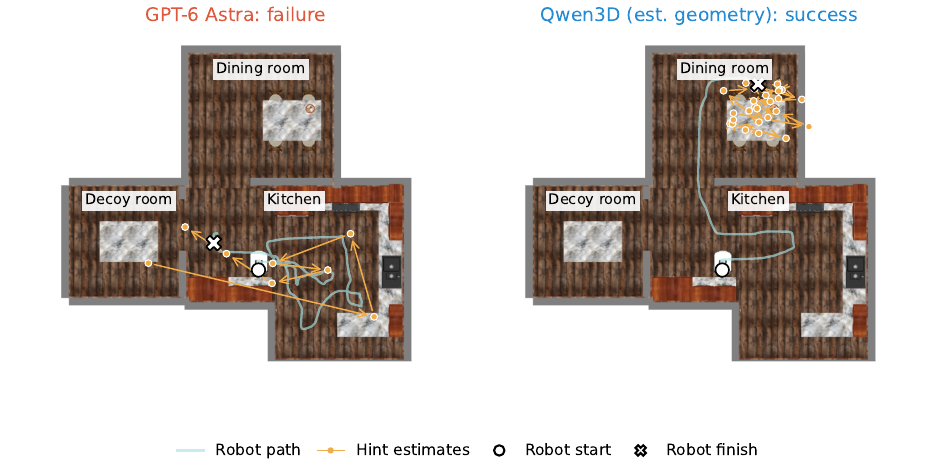}
\caption{Comparing navigation hints between the GPT-6 Astra and Qwen3D (est. geometry) planners in the \texttt{DeliverBrewedCoffee} task from the \texttt{Unseen-Hard} set. We visualize the predicted navigation hints {at each planner's update interval (6.4\,s for Astra and 0.8\,s for Qwen3D).} We observe that Astra's predictions are extremely inconsistent, leading the policy to wander aimlessly. On the other hand, Qwen3D consistently predicted a hint near the table, allowing the robot to complete the task.}
    \label{fig:app-astra-nav-hints}
\end{figure}

%% file: tables/app_vsibench.tex
\begin{table}[H]
    \centering
    \footnotesize
    \caption{VSI-Bench results. Our models start from Qwen3-VL-4B and are trained on VSI-590K only; they are evaluated with 64 frames at 64 visual tokens per frame. Published results are from \citet{yang2026cambrianpposegroundedvideounderstanding}; $^\dagger$ is Cambrian-S-7B finetuned only on VSI-590K, and ``64 fr.'' rows are its frame-matched ablation (overall only). Numerical categories use mean relative accuracy, multiple-choice categories use accuracy, and Avg.\ is the equal-weight mean of the eight categories. Our CS and CP reimplementations are competitive with the published Cambrian models.}
    \label{tab:app-vsibench}
    \resizebox{\linewidth}{!}{\begin{tabular}{llc cccc cccc}
        \toprule
        & & & \multicolumn{4}{c}{Numerical} & \multicolumn{4}{c}{Multiple choice} \\
        \cmidrule(lr){4-7} \cmidrule(lr){8-11}
        Model & Steps & Avg. & Count & Abs.\ dist. & Obj.\ size & Room size & Rel.\ dist. & Rel.\ dir. & Route & Appr.\ order \\
        \midrule
        \multicolumn{11}{l}{\textit{Published, 7B}} \\
        VLM-3R & -- & 60.9 & 70.2 & 49.4 & 69.2 & 67.1 & 65.4 & 80.5 & 45.4 & 40.1 \\
        Cambrian-S & -- & 67.5 & 73.2 & 50.5 & 74.9 & 72.2 & 71.1 & 76.2 & 41.8 & 80.1 \\
        Cambrian-S$^\dagger$ & -- & 69.2 & 73.6 & 53.7 & 75.2 & 74.7 & 71.5 & 82.0 & 38.7 & 84.3 \\
        Cambrian-P & -- & 73.7 & 74.9 & 60.1 & 76.0 & 76.9 & 74.8 & 89.5 & 52.6 & 85.0 \\
        Cambrian-P w/o pose, 64 fr. & -- & 70.3 & -- & -- & -- & -- & -- & -- & -- & -- \\
        Cambrian-P, 64 fr. & -- & 73.1 & -- & -- & -- & -- & -- & -- & -- & -- \\
        \midrule
        \multicolumn{11}{l}{\textit{Ours, Qwen3-VL-4B}} \\
        Stock & -- & 58.4 & 68.6 & 50.5 & 75.6 & 61.2 & 58.2 & 50.0 & 34.0 & 69.4 \\
        CS & 3k & 70.8 & 73.5 & 55.1 & 76.1 & 72.3 & 74.1 & 85.8 & 44.8 & 84.6 \\
        CS & 7k & 71.1 & 71.3 & 59.5 & 74.6 & 74.7 & 72.7 & 85.0 & 45.9 & 85.0 \\
        CP & 3k & 71.7 & 70.2 & 58.2 & 76.1 & 72.9 & 71.0 & 92.0 & 48.5 & 85.1 \\
        \bottomrule
    \end{tabular}}
\end{table}

%% file: tables/spatial_labels.tex
\begin{table}[H]
    \centering
    \footnotesize
    \caption{{Effect of supervision density on CP bearing accuracy (\%, within one bin) at 10k steps. Six labels per tour improve accuracy on every split, especially RoboCasa.}}
    \label{tab:spatial-labels}
    \begin{tabular}{lccc}
        \toprule
        {\# Labels} & {Houses} & {Easy} & {Hard} \\
        \midrule
        {1} & {74.3} & {39.8} & {33.8} \\
        {6} & {\textbf{78.5}} & {\textbf{48.7}} & {\textbf{40.3}} \\
        \bottomrule
    \end{tabular}
\end{table}

%% file: tables/rebuttal_paired_significance.tex
\begin{table}[H]
    \centering
    \footnotesize
    \setlength{\tabcolsep}{6pt}
    \caption{{Paired comparisons of estimated-geometry Q3D against each other method on \texttt{Unseen-Hard}, using the original tours and 200 matched episodes. Cells give two-sided permutation-test $p$-values, Holm-adjusted across the seven comparisons within each column. We enumerate all $2^{10}=1{,}024$ method-label swaps at the layout level, preserving shared-layout dependence; validity assumes method-label exchangeability within layout under the null. PR denotes placement rate and SR full-task success rate. GT geometry is privileged.}}
    \label{tab:app-paired-significance}
    \begin{tabular}{lcccc}
        \toprule
        {Comparison method} & \multicolumn{2}{c}{{$\pi_{0.5}$ executor}} & \multicolumn{2}{c}{{XR-1 executor}} \\
        \cmidrule(lr){2-3} \cmidrule(lr){4-5}
        {} & {PR} & {SR} & {PR} & {SR} \\
        \midrule
        {Flat} & {$0.059$} & {$1.000$} & {$0.014$} & {$0.016$} \\
        {Hier., no nav hint} & {$0.059$} & {$1.000$} & {$0.014$} & {$0.014$} \\
        {Stock Qwen3-VL-4B} & {$0.035$} & {$1.000$} & {$0.014$} & {$0.014$} \\
        {CS} & {$0.027$} & {$1.000$} & {$0.014$} & {$0.014$} \\
        {CP} & {$0.102$} & {$1.000$} & {$0.014$} & {$0.018$} \\
        {V3R} & {$0.180$} & {$1.000$} & {$0.014$} & {$0.018$} \\
        \midrule
        {Q3D, GT geometry} & {$0.059$} & {$1.000$} & {$0.053$} & {$0.688$} \\
        \bottomrule
    \end{tabular}
\end{table}